\pdfoutput=1
\documentclass[10pt,twocolumn]{article}
\usepackage{arxiv_hdr}

\title{Robust Multi-Exposure HDR Reconstruction via Hierarchical \\ Bracket Synthesis and Feature Adaptation}

\author{%
  Xiyuan Yuan\textsuperscript{$*$}\qquad
  Wanjie Sun\textsuperscript{$*\dagger$}%
}

\affiliation{%
  School of Remote Sensing and Information Engineering, Wuhan University, Wuhan, China%
}

\emails{\{yuanxiyuan, sunwanjie\}@whu.edu.cn}

\codelink{\url{https://github.com/whuyuanxy/HBS-HFANet}}

\begin{document}

\maketitle

\begin{abstract}
Multi-exposure high dynamic range (HDR) reconstruction aims to recover scene radiance from differently exposed low dynamic range (LDR) images. Existing methods primarily focus on improving alignment and fusion, yet are typically trained on paired datasets acquired or constructed under constrained conditions with limited bracket-formation variability. To address this limitation, we introduce complementary designs at the data and model levels that share a hierarchical organization. First, we propose Hierarchical Bracket Synthesis (HBS), an imaging-inspired data synthesis pipeline that models capture variations hierarchically at the bracket, frame, and spatial levels while preserving their conditional dependencies and supervision consistency to generate diverse yet coherent exposure stacks. Second, we introduce a Hierarchical Feature Adaptation Network (HFANet). A spatially varying representation with a brightness prior, a frame-relative representation, and a bracket-shared context jointly guide feature adaptation, enabling the network to accommodate complex bracket-formation conditions without explicit camera metadata. We further employ an alignment-free fusion backbone that combines shifted-window attention with efficient linear attention for complementary local and global modeling. Experiments on multiple HDR benchmarks show that HBS consistently improves representative reconstruction methods, while HFANet achieves superior performance with relatively low parameter and computational cost and further benefits from HBS.
\end{abstract}

\section{Introduction}
\label{sec:introduction}

\begin{figure}[!t]
\centering
\includegraphics[width=\columnwidth]{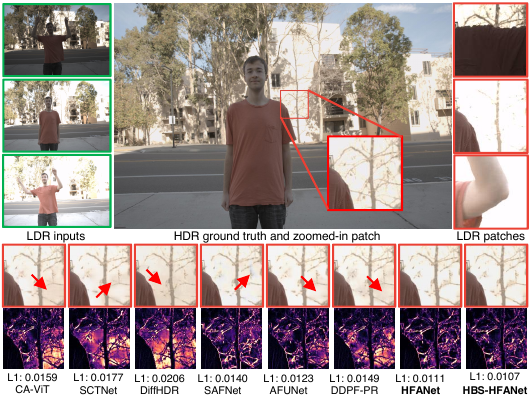}
\caption{Comparison of our HFANet and HBS-HFANet with competing methods under extreme exposure conditions and foreground occlusion on a representative scene from Kalantari's dataset~\cite{kalantari2017deep}. The last row shows $\ell_1$ error maps on a shared scale.}
\label{fig:first_page}
\end{figure}

High dynamic range (HDR) imaging aims to recover scene radiance beyond what conventional cameras can capture in a single exposure. Multi-exposure HDR reconstruction addresses this limitation by fusing differently exposed low dynamic range (LDR) images into a linear HDR radiance map~\cite{debevec1997recovering}. Short exposures retain highlight details, whereas long exposures provide cleaner measurements in dark regions. In dynamic scenes, however, sequential capture introduces camera and object motion, occlusion, saturation, underexposure, noise, and exposure-dependent motion blur, making the input frames spatially inconsistent and unevenly reliable~\cite{sen2012robust,hu2013saturation,kalantari2017deep,chi2023svhdr,liu2023mobilehdr}. As illustrated in Fig.~\ref{fig:first_page}, severe saturation and foreground motion can jointly leave some observations radiometrically incomplete while making others spatially misleading. Robust fusion thus requires not only exploiting complementary radiance information, but also reliably handling incomplete and inconsistent observations.

Learning-based methods have substantially advanced dynamic HDR reconstruction through improved alignment, selective fusion, and long-range feature interaction~\cite{yan2019attention,liu2022contextaware,tel2023alignment,li2025afunet}. However, most of these methods rely on supervised training with paired dynamic exposure brackets and spatially aligned HDR references~\cite{prabhakar2021fewshot}. Acquiring such pairs is inherently difficult because the reference must remain radiometrically valid while the inputs contain realistic motion, occlusion, and exposure-dependent effects. Existing datasets therefore typically rely on controlled capture or constrained data construction, leaving many practical bracket-formation conditions under-represented~\cite{kalantari2017deep,tel2023alignment,wang2026s2r,qu2026ntire}. This limitation becomes particularly critical when severe saturation, foreground motion, and occlusion occur simultaneously, as in Fig.~\ref{fig:first_page}. Although recent synthetic and real-world datasets broaden scene and motion diversity~\cite{wang2026s2r,qu2026ntire}, explicit modeling of cross-level bracket-formation dependencies within paired HDR training data remains limited.

More fundamentally, practical exposure brackets cannot be characterized by independently sampled motion, noise, blur, or exposure perturbations. Their formation factors act at three coupled scopes. Factors shared across the bracket describe camera response and color-processing properties. Frame-specific factors (such as exposure settings and handheld camera motion) jointly influence brightness, saturation, noise, and motion blur, while spatially varying factors govern local foreground motion, visibility, illumination, and information loss~\cite{brooks2019unprocessing,xu2025adaptiveae}. These factors are conditionally dependent rather than freely interchangeable. For example, changing exposure settings simultaneously alters signal intensity, saturation, noise statistics, and motion blur, whereas color-processing and response properties remain largely shared across exposures~\cite{hasinoff2010noiseoptimal,xu2025adaptiveae}. Existing acquisition and synthesis pipelines model diverse capture factors, while their cross-level dependencies remain less explicitly represented~\cite{hu2020sensorrealistic,wang2026s2r}. Meanwhile, most existing encoders process each exposure with fixed, uniform feature extractors without adapting features across spatial, frame-relative, and bracket-shared contexts. Robust HDR reconstruction therefore benefits from both hierarchically structured bracket synthesis and condition-aware feature adaptation.

We therefore develop a unified framework integrating data synthesis and network design for robust multi-exposure HDR reconstruction. At the data level, Hierarchical Bracket Synthesis (HBS) instantiates an imaging-inspired formation model by conditionally sampling hierarchical capture factors across the bracket, frame, and spatial scopes while synchronizing foreground and color transformations with the HDR reference, producing diverse yet coherent exposure stacks paired with valid HDR supervision. Complementing this data design through a shared hierarchical inductive organization, the proposed Hierarchical Feature Adaptation Network (HFANet) adapts shallow exposure features using spatially varying, frame-relative, and bracket-shared representations inferred directly from the input bracket before fusion. An alignment-free backbone then combines shifted-window attention~\cite{liu2021swin} with efficient linear attention~\cite{katharopoulos2020transformers,han2024mlla,gu2025acl} to capture complementary local structures and global dependencies. Experiments on three quantitative benchmarks demonstrate that HBS consistently benefits representative HDR reconstruction methods across diverse architectures, while HFANet achieves superior performance under both standard paired training and training with HBS.

Our main contributions are summarized as follows:
\begin{itemize}
\item We formulate multi-exposure imaging variations through conditionally structured factors across the bracket, frame, and spatial levels, addressing the limited coverage of realistic capture conditions in supervised HDR reconstruction.
\item We propose HBS, an imaging-inspired online synthesis pipeline that conditionally samples capture factors across these three levels to generate diverse yet coherent LDR brackets paired with valid HDR supervision.
\item We introduce HFANet, whose Hierarchical Feature Adaptation Module (HFAM) integrates spatially varying, frame-relative, and bracket-shared representations via a compact adaptive dictionary before alignment-free local--global fusion. Extensive experiments demonstrate the effectiveness and efficiency of HFANet, as well as the broad applicability of HBS across HDR reconstruction methods.
\end{itemize}

\section{Related Work}
\label{sec:related_work}

\subsection{Learning-Based Dynamic HDR Reconstruction}
\label{sec:related_hdr_recon}

Early multi-exposure HDR reconstruction relied on explicit pixel alignment or patch optimization to suppress ghosting~\cite{debevec1997recovering,sen2012robust,hu2013saturation}. Kalantari and Ramamoorthi~\cite{kalantari2017deep} pioneered learning-based dynamic HDR imaging by combining optical-flow alignment with CNN merging. Because image-space flow becomes unreliable under saturation and large motion, subsequent CNN methods shifted toward homography-aligned translation (DeepHDR~\cite{wu2018deep}), reference-guided spatial attention (AHDRNet~\cite{yan2019attention}), non-local correlation (NHDRRNet~\cite{yan2020nonlocal}), and deformable feature alignment~\cite{pu2020pamnet,liu2021adnet}. To capture long-range cross-exposure dependencies, Transformer architectures such as CA-ViT~\cite{liu2022contextaware}, HyHDRNet~\cite{yan2023hyhdr}, and alignment-free SCTNet~\cite{tel2023alignment} integrate local detail extraction with global context modeling. More recent frameworks further refine alignment and fusion via selective optical flow (SAFNet~\cite{kong2024safnet}), deep unfolding (AFUNet~\cite{li2025afunet}), and dual-domain spatial--frequency interaction (DDPF-PR~\cite{zhou2026sfi}), alongside few-shot and self-supervised studies that reduce reliance on paired supervision~\cite{prabhakar2021fewshot,yan2023smae,zhang2024selfhdr}.

When severe saturation and foreground occlusion jointly destroy valid observations across frames, generative priors offer an alternative for hallucinating missing content. HDR-GAN~\cite{niu2021hdr} introduces adversarial learning for detail recovery under large motion. UltraFusion~\cite{chen2025ultrafusion} formulates extreme exposure fusion as diffusion-based guided inpainting with video optical-flow occlusion masks to produce display-ready LDR outputs. For linear HDR reconstruction, diffusion-based methods such as DiffHDR~\cite{yan2024toward}, LF-Diff~\cite{hu2024generating}, and GMODiff~\cite{hu2026gmodiff} strengthen missing-detail synthesis, yet often incur high computational cost or risk radiometric inconsistency. In contrast, HFANet remains lightweight and deterministic, focusing on hierarchical pre-fusion feature adaptation.

\subsection{HDR Data Acquisition and Synthesis}
\label{sec:related_hdr_data}

Acquiring paired dynamic HDR datasets is inherently labor-intensive because realistic moving exposure brackets must be paired with spatially aligned, radiometrically accurate HDR references. The widely used Kalantari dataset~\cite{kalantari2017deep} constructs HDR ground truth from static tripod-mounted brackets and assembles dynamic three-frame inputs with controlled foreground motion. Subsequent benchmarks such as Tel~\cite{tel2023alignment} and Challenge123~\cite{kong2024safnet} expand scene diversity, object motion, and saturation severity, while Mobile-HDR~\cite{liu2023mobilehdr}, SV-HDR~\cite{chi2023svhdr}, and the NTIRE 2026 RAIM Challenge~\cite{qu2026ntire} highlight practical capture variations including raw-domain noise, photon-limited imaging, illumination variation, and handheld camera jitter. Nevertheless, controlled capture protocols still cover only a narrow slice of practical bracket-formation variability.

Recent studies address data scarcity and real-world imaging variations through synthetic data pipelines or joint restoration modeling. Hu~\etal~\cite{hu2020sensorrealistic} build a sensor-realistic data engine that converts rendered game-engine scenes into multi-exposure stacks with device-specific color transforms and sensor noise. S2R-HDR~\cite{wang2026s2r} substantially scales scene and motion diversity by rendering 24,000 Unreal Engine~5 HDR scenes with synthetic Gaussian noise for pretraining prior to real-data fine-tuning. In parallel, restoration-oriented HDR methods address specific sensing conditions. Chi~\etal~\cite{chi2023svhdr} model spatially varying signal-to-noise ratios (SNR) with an exposure-shared processing block for photon-limited capture, Wen~\etal~\cite{wen2025jointdenoiseblur} jointly perform denoising, deblurring, and HDR fusion, ID-HDRI~\cite{ma2025idhdri} unifies deblurring and HDR imaging in dynamic scenes, and Zhang~\etal~\cite{zhang2025bracketing} unify multi-exposure denoising, deblurring, super-resolution, and HDR restoration via synthetic pretraining and self-supervised real-world adaptation.

Although these studies expand scene diversity or address individual restoration tasks such as denoising and deblurring, most existing pipelines model isolated factors independently rather than their underlying cross-level interactions~\cite{hasinoff2010noiseoptimal,brooks2019unprocessing,robidoux2021hdrpipeline,xu2025adaptiveae}. As a result, many realistic combinations of interdependent imaging variations remain under-represented in paired training data. In contrast, HBS provides a systematic synthesis framework that conditionally samples coupled capture factors across the bracket, frame, and spatial levels, broadening the coverage of complex multi-exposure conditions while preserving coherent HDR supervision.

\section{Proposed Method}
\label{sec:method}

Our framework addresses robust multi-exposure HDR reconstruction from complementary data and model perspectives through Hierarchical Bracket Synthesis (HBS) and the Hierarchical Feature Adaptation Network (HFANet). At the data level, HBS conditionally samples capture variations across the bracket, frame, and spatial levels to construct diverse yet coherent paired exposure brackets. At the model level, HFANet extracts shallow features from each LDR exposure, adapts them via the Hierarchical Feature Adaptation Module (HFAM) using corresponding spatial, frame-relative, and bracket-shared representations inferred directly from the input bracket, and aggregates them with an alignment-free local--global fusion backbone for linear HDR reconstruction. Additional implementation details are provided in Appendices~\ref{app:hbs_details} and~\ref{app:eval_protocols}.

\subsection{Hierarchical Bracket Synthesis}
\label{sec:hbs}

\begin{figure}[!t]
  \centering
  \includegraphics[width=0.98\columnwidth]{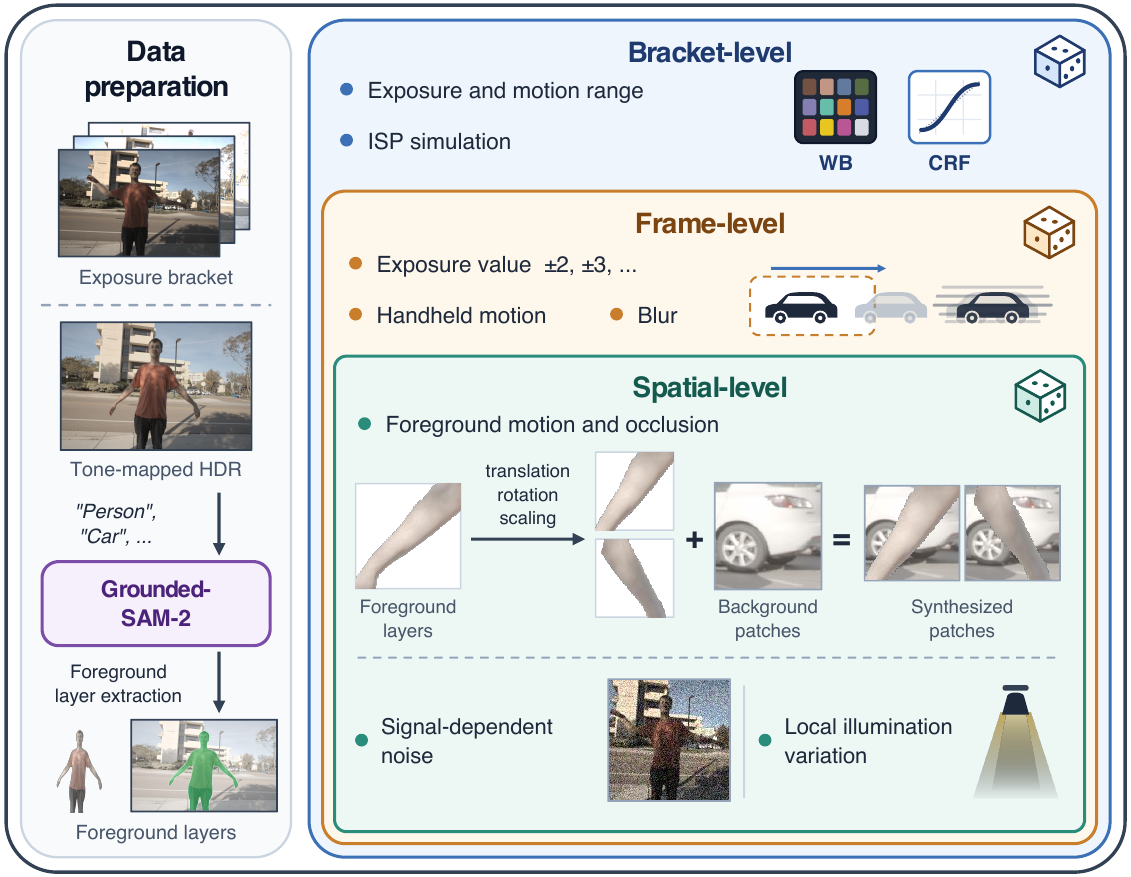}
  \caption{Overview of Hierarchical Bracket Synthesis (HBS). HBS conditionally samples capture variables across bracket, frame, and spatial levels and synthesizes radiance-domain foreground motion and occlusion, producing diverse LDR brackets paired with target-consistent HDR supervision.}
  \label{fig:hbs_overview}
\end{figure}

HBS organizes capture variations according to their imaging scopes. Camera processing and white-balance characteristics are shared across the bracket, exposure settings and handheld camera motion vary between frames, and foreground motion, occlusion, local radiance variation, and signal-dependent noise vary spatially~\cite{brooks2019unprocessing,xu2025adaptiveae}. Rather than treating these factors as independent image-space perturbations, HBS samples them conditionally across levels and instantiates them through a unified rendering sequence, as illustrated in Fig.~\ref{fig:hbs_overview}.

For an $N$-frame exposure bracket ($N=3$, with the middle exposure serving as reference $r=2$), let $\mathcal{E}^0=\{E_i^0\}_{i=1}^{N}$ denote the linear-domain base radiance sequence supplied to HBS. The hierarchical sampling process is defined as
\begin{equation}
\begin{aligned}
\mathbf{b} &\sim p_{\mathrm{B}}(\mathbf{b}), \\
\mathbf{f}_{1:N} &\sim p_{\mathrm{F}}(\mathbf{f}_{1:N}\mid\mathcal{E}^0,\mathbf{b}), \\
\mathbf{s}_{1:N} &\sim p_{\mathrm{S}}(\mathbf{s}_{1:N}\mid\mathcal{E}^0,\mathbf{b},\mathbf{f}_{1:N})
\end{aligned}
\label{eq:hbs_hierarchy}
\end{equation}
Here, $\mathbf{b}$ represents the bracket-shared ISP and acquisition regime, $\mathbf{f}_{1:N}$ contains the frame-level exposure and camera motion states, and $\mathbf{s}_{1:N}$ contains the spatial-level foreground, local radiance, and sensor-noise variables. Conditioning each finer level on coarser capture states maintains cross-frame coherence and supervision validity across the bracket. Table~\ref{tab:hbs_dependencies} summarizes each sampled variable, its scope, conditioning parents, and rendering role.

\begin{table*}[!t]
\centering
\caption{Summary of hierarchical variables in HBS, showing each variable's scope, conditioning dependencies, and rendering role.}
\label{tab:hbs_dependencies}
\footnotesize
\setlength{\tabcolsep}{4pt}
\begin{tabular*}{\textwidth}{@{\extracolsep{\fill}}lllll@{}}
\toprule
Scope & Variable & Meaning & Parents & Affected Stage \\
\midrule
\multirow{2}{*}{Bracket ($\mathbf{b}$)}
  & $\boldsymbol{\psi}=\{\gamma', G_{\mathrm{wb}}\}$ & Simplified ISP (gamma, white balance) & --- & Color transform \& encoding \\
  & $c_{\mathrm{dyn}}$ & Stack-wide exposure/motion regime & --- & Bounds on $\{\epsilon_i, \Delta_i\}$ \\
\midrule
\multirow{2}{*}{Frame ($\mathbf{f}_{1:N}$)}
  & $T_i, g_i, \epsilon_i$ & Shutter, gain \& exposure deviation & $\mathcal{E}^0, c_{\mathrm{dyn}}$ & Exposure integration $S_i$ \\
  & $\Delta_i(\tau)$ & Camera displacement \& motion trajectory & $c_{\mathrm{dyn}}$ & Misalignment \& motion blur \\
\midrule
\multirow{3}{*}{Spatial ($\mathbf{s}_{1:N}$)}
  & $(M, R), \{\mathcal{A}_i\}$ & Foreground mask, radiance \& warps & $\mathcal{E}^0$ & Foreground compositing \\
  & $G_i(x)$ & Anisotropic Gaussian illumination field & $\mathcal{E}^0, \mathbf{f}_{1:N}$ & Local radiance modulation \\
  & $n_i(x)$ & Signal-dependent shot \& read noise & $S_i(x), g_i$ & Sensor noise injection \\
\bottomrule
\end{tabular*}
\end{table*}

\paragraph{Bracket-level realization.}
HBS samples $\mathbf{b}=\{\boldsymbol{\psi}, c_{\mathrm{dyn}}\}$ once per bracket. We adopt a simplified ISP model $\boldsymbol{\psi}=\{\gamma', G_{\mathrm{wb}}\}$ comprising power-law gamma encoding and diagonal white balance~\cite{grossberg2003response,robidoux2021hdrpipeline}, where $\gamma'$ and $G_{\mathrm{wb}}$ denote the response exponent and white-balance gains, respectively. Sharing $\boldsymbol{\psi}$ maintains consistent response and color characteristics across all exposures in the stack, while the acquisition regime $c_{\mathrm{dyn}}$ specifies stack-wide exposure and motion bounds that condition frame-level sampling.

\paragraph{Frame-level realization.}
Conditioned on $\mathcal{E}^0$ and $\mathbf{b}$, each exposure bracket follows a nominal EV-offset pattern $\{v_i\}_{i=1}^{N}$ with relative exposure scales $t_i=2^{v_i}$. Each exposure constrains the product of shutter duration $T_i$ and sensor gain $g_i$ relative to the reference exposure $r=2$:
\begin{equation}
\frac{T_i g_i}{T_r g_r} = 2^{v_i + \epsilon_i}
\label{eq:hbs_exposure}
\end{equation}
where $v_r=\epsilon_r=0$ and $\epsilon_i$ denotes a bounded relative exposure deviation for non-reference frames. Longer shutter durations widen the temporal integration interval and induce stronger motion blur, whereas higher gain amplifies sensor noise~\cite{hasinoff2010noiseoptimal,xu2025adaptiveae}. Under $c_{\mathrm{dyn}}$, camera trajectories $\Delta_i(\tau)$ are sampled for non-reference frames while keeping the reference anchored, producing both inter-frame misalignment and orientation-coupled intra-exposure motion blur.

\paragraph{Spatial-level realization and foreground synthesis.}
At the spatial level, HBS models object-level foreground motion, occlusion, smooth local radiance variation, and signal-dependent sensor noise. Because dynamic ghosting in real brackets arises largely from moving foreground subjects whose boundaries occlude and disocclude the background across exposures, we construct an offline foreground-radiance bank strictly from the HDR references of the training split, ensuring zero test-data leakage and zero inference-time dependency. Using frozen Grounding DINO~\cite{liu2024grounding} and SAM~2~\cite{ravi2025sam2} on tone-mapped training HDR references, candidate moving foreground instances are detected, visually screened, and refined via morphological filtering to extract boundary-centered linear-radiance and binary-mask crops.

During training, a shared foreground pair $(M, R)$ is drawn for the bracket. We fix the reference transform to the identity ($\mathcal{A}_r=\mathcal{I}$) and sample bounded affine warps $\{\mathcal{A}_i\}_{i\neq r}$ (rotation, scaling, and translation) for the non-reference frames, yielding $M_i=\mathcal{A}_i(M)$ and $R_i=\mathcal{A}_i(M\odot R)$. To further simulate gradual local illumination changes without artificial patch boundaries, HBS samples a smooth modulation map $G_i(x)$ from an anisotropic 2D Gaussian field. Combining foreground compositing and local radiance modulation yields the synthesized linear radiance at spatial coordinate $x$:
\begin{equation}
E_i(x) = G_i(x) \odot \Bigl(\bigl[1 - M_i(x)\bigr]\odot E_i^0(x) + R_i(x)\Bigr)
\label{eq:hbs_spatial}
\end{equation}
where $\odot$ denotes element-wise multiplication. Applying the identical reference placement ($\mathcal{A}_r=\mathcal{I}$) to both $E_r^0$ and the linear HDR supervision $H$ preserves exact geometric and radiometric alignment at the reference timestamp, while the warped non-reference foregrounds create realistic displacement and occlusion conflicts. Signal-dependent sensor noise is subsequently added pixelwise after exposure integration, as defined in Eq.~\eqref{eq:hbs_rendering}.

\paragraph{Unified image-formation rendering.}
All sampled variables across the three hierarchical levels are instantiated in physical imaging order through a common rendering process:
\begin{equation}
\left\{
\begin{aligned}
S_i(x) &= g_i \int_{0}^{T_i} E_i\!\bigl(x+\Delta_i(\tau)\bigr)\,\mathrm{d}\tau, \\[3pt]
n_i(x)\mid S_i(x) &\sim \mathcal{N}\!\bigl(0,\, a_n S_i(x) + b_n\bigr), \\[3pt]
\widetilde{I}_i(x) &= \mathcal{P}_{\boldsymbol{\psi}}\!\bigl(S_i(x)+n_i(x)\bigr)
\end{aligned}
\right.
\label{eq:hbs_rendering}
\end{equation}
where $a_n$ and $b_n$ parameterize the signal-dependent shot-noise and signal-independent read-noise variance components~\cite{foi2008poissonian,hu2020sensorrealistic}, respectively, and $\mathcal{P}_{\boldsymbol{\psi}}$ denotes the shared simplified ISP mapping (including range clipping and quantization). Because exposure scaling, motion blur, signal-dependent noise, clipping, and shared ISP mapping act sequentially along the same pipeline, the resulting imaging variations remain mutually coherent.

\begin{figure*}[!t]
  \centering
  \includegraphics[width=\textwidth]{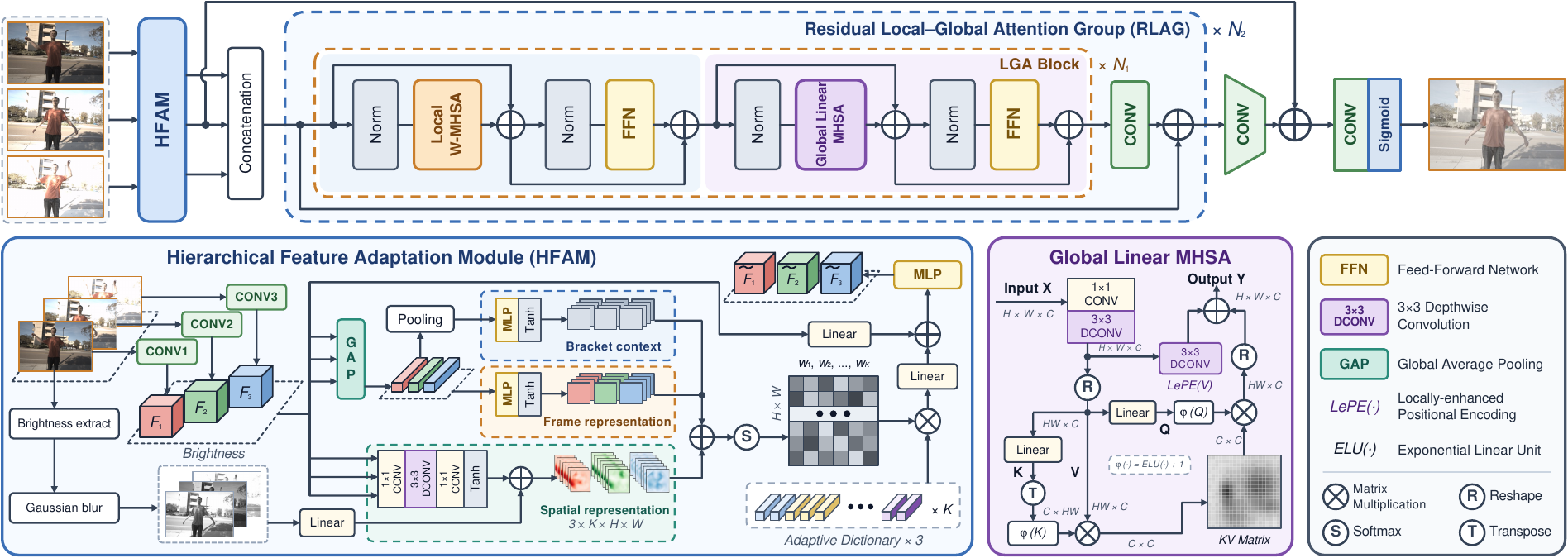}
  \caption{Overview of HFANet. Shallow features extracted per exposure are adapted by the Hierarchical Feature Adaptation Module (HFAM) using spatially varying, frame-relative, and bracket-shared contexts to route coefficients over frame-specific adaptive dictionaries. Adapted features are then fused by alternating shifted Local W-MHSA and Global Linear MHSA blocks with a reference-feature skip connection.}
  \label{fig:hfanet_architecture}
\end{figure*}

\paragraph{Dataset construction routes.}
Given a captured training bracket $\{I_i\}_{i=1}^{N}$ with exposure times $\{t_i\}_{i=1}^{N}$ and linear HDR target $H$, HBS assembles training samples online from three complementary routes without storing a pre-generated synthetic dataset:
\begin{itemize}
\item \textbf{Route A (Original captures).} The captured LDR bracket and its HDR ground truth are retained unchanged, preserving authentic real-scene motion and camera statistics.
\item \textbf{Route B (Exposure bracket re-rendering).} Each captured frame $I_i$ is approximately linearized and exposure-normalized as $L_i(x)=I_i(x)^{\gamma_0}/t_i$ ($\gamma_0=2.2$), providing frame-specific base radiance $E_i^0=L_i$ for HBS~\cite{kalantari2017deep,yan2019attention}. While approximate inverse gamma cannot recover already-clipped radiance, Route~B preserves authentic captured inter-frame dynamics while expanding exposure, motion, noise, and foreground variations.
\item \textbf{Route C (HDR-to-bracket rendering).} The linear HDR ground truth serves as a clean static base radiance ($E_i^0=H$ for all $i$), offering unclipped dynamic range and greater flexibility in sampling diverse capture states.
\end{itemize}

Operations restricted to LDR formation leave $H$ unchanged, whereas transformations of scene radiance, color, or reference-frame foreground placement are propagated consistently to the HDR supervision, followed by clipping $H$ to the normalized target range $[0,1]$.

\subsection{Hierarchical Feature Adaptation Network}
\label{sec:hfanet}

Although frames within a dynamic exposure bracket share a common imaging pipeline, they are acquired under distinct exposure settings and frame-specific capture states. Consequently, observations can differ markedly in brightness, visibility, noise, blur, and spatial content: a region that is informative in one frame may be saturated, underexposed, blurred, or displaced in another. Features extracted independently from each exposure can therefore be difficult to compare and fuse reliably.

Given an $N$-frame bracket $\{I_i\}_{i=1}^{N}$ ($N=3$, reference frame $r=2$), we compute the exposure-normalized linear proxy $L_i = I_i^{\gamma_0}/t_i$ ($\gamma_0=2.2$) and extract frame-specific shallow features $F_i = \operatorname{Conv}_i([L_i, I_i]) \in \mathbb{R}^{h\times w\times C}$ from each six-channel dual-domain input. Here, $L_i$ provides a coarse radiometric coordinate for cross-exposure comparison, whereas $I_i$ retains camera-domain cues about saturation, noise, and local observation reliability. However, independent shallow convolutions provide no explicit mechanism for conditioning each frame's representation on spatially varying reliability or on its relationship to the rest of the bracket. As shown in Fig.~\ref{fig:hfanet_architecture}, HFANet addresses this with the Hierarchical Feature Adaptation Module (HFAM), followed by an alignment-free local--global fusion backbone.

\paragraph{Hierarchical Feature Adaptation Module.}
Echoing the three-level structure of bracket formation, HFAM predicts spatially varying, frame-conditioned adapter weights from three complementary cues inferred directly from the observed bracket: a spatial representation with a brightness prior, a frame-relative representation, and a bracket-shared context. First, a low-frequency brightness map $B_i$ is computed from $I_i$ via channel averaging and Gaussian smoothing, and combined with local spatial features to obtain the spatial routing term $\mathbf{u}_i^{\mathrm{S}}(x) = f_b(B_i(x)) + f_s(F_i)(x)$, where $f_b$ and $f_s$ project the brightness prior and local feature content into a common $K$-dimensional routing space. The brightness prior supplies an explicit cue to local exposure state, while $f_s(F_i)$ preserves fine structural and local capture cues.

To characterize the global condition of each exposure relative to the complete stack, HFAM pools each shallow feature into a frame descriptor $\mathbf{q}_i = f_q(\operatorname{GAP}(F_i))$. Averaging across exposures yields the bracket-shared context, while centering each descriptor against this average yields the frame-relative representation:
\begin{equation}
\mathbf{q}^{\mathrm{B}} = \frac{1}{N}\sum_{j=1}^{N}\mathbf{q}_j, \qquad \mathbf{q}_i^{\mathrm{F}} = \mathbf{q}_i - \mathbf{q}^{\mathrm{B}}
\label{eq:hfam_context}
\end{equation}
Thus, $\mathbf{q}^{\mathrm{B}}$ summarizes common statistics of the current stack, whereas $\mathbf{q}_i^{\mathrm{F}}$ isolates how exposure $i$ deviates from that shared context without requiring camera metadata.

Rather than densely predicting an unconstrained $C$-dimensional adjustment vector at every pixel, HFAM predicts $K$ soft routing coefficients over a compact, learnable, frame-specific dictionary $\mathbf{D}_i \in \mathbb{R}^{K\times C}$~\cite{zhang2024atd}:
\begin{equation}
\begin{aligned}
\boldsymbol{\alpha}_i(x) &= \operatorname{Softmax}\mkern 2mu\Bigl(\mathbf{u}_i^{\mathrm{S}}(x) + f_{\mathrm{F}}(\mathbf{q}_i^{\mathrm{F}}) + f_{\mathrm{B}}(\mathbf{q}^{\mathrm{B}})\Bigr), \\
Z_i(x) &= \boldsymbol{\alpha}_i(x)^{\mathsf{T}}\mathbf{D}_i
\end{aligned}
\label{eq:hfam_routing}
\end{equation}
where $f_{\mathrm{F}}$ and $f_{\mathrm{B}}$ project the frame-relative and bracket-shared contexts into spatially broadcast routing biases. Consequently, the same local intensity can trigger different adaptations depending on both the exposure's relative state and the overall bracket context. The synthesized embedding $Z_i$ is then fused with $F_i$ through a residual adaptation block:
\begin{equation}
\widetilde{F}_i = F_i + \operatorname{MLP}_i\bigl(F_i, Z_i\bigr)
\label{eq:hfam_adaptation}
\end{equation}
where $\operatorname{MLP}_i$ projects and sums $F_i$ and $Z_i$ before applying a convolutional feed-forward refinement. The residual path retains the original representation while the adaptation branch introduces a context-dependent adjustment.

\paragraph{Alignment-Free Local--Global Attention Fusion.}
HFAM adapts per-exposure features prior to fusion without performing explicit spatial warping. We concatenate the adapted features $[\widetilde{F}_1,\ldots,\widetilde{F}_N]$ and feed them into a full-resolution fusion backbone $\mathcal{F}_{\mathrm{fus}}$ consisting of $N_2$ Residual Local--Global Attention Groups (RLAGs), each containing $N_1$ Local--Global Attention (LGA) Blocks, followed by channel compression. Within each LGA Block, shifted Local Window MHSA (W-MHSA)~\cite{liu2021swin} aggregates nearby structures and fine correspondence, followed by a convolutional FFN (ConvFFN). Global Linear MHSA then enables image-wide interaction across large displacements and spatially separated reliable regions, followed by a second ConvFFN.

Our Global Linear MHSA adopts the linear-attention formulation of ACL~\cite{gu2025acl}, which is closely related to MLLA~\cite{han2024mlla} without rotary position embeddings (RoPE). For each attention head with $Q, K, V \in \mathbb{R}^{P\times C_h}$ ($P=hw$), we apply the positive kernel mapping $\varphi(z)=\operatorname{ELU}(z)+1$ elementwise to obtain $Q'=\varphi(Q)$ and $K'=\varphi(K)$~\cite{katharopoulos2020transformers}, and compute
\begin{equation}
\operatorname{GLA}(Q,K,V) = \frac{Q'\bigl(K'^{\mathsf{T}}V\bigr)}{Q'\bigl(\sum_{j=1}^{P}K'_j\bigr)^{\mathsf{T}}+\varepsilon} + \operatorname{LePE}(V)
\label{eq:global_linear_attention}
\end{equation}
where $\operatorname{LePE}(V)$ denotes Locally-enhanced Positional Encoding implemented via a $3\times 3$ depthwise convolution on $V$, and $\varepsilon$ ensures numerical stability. Evaluating $K'^{\mathsf{T}}V$ first avoids forming the $P\times P$ attention matrix, yielding $\mathcal{O}(P)$ complexity in spatial resolution.

Finally, the fused backbone output is combined with the adapted reference feature $\widetilde{F}_r$ ($r=2$) as a structural anchor and decoded into the linear HDR prediction:
\begin{equation}
\widehat{H} = \operatorname{Sigmoid}\mkern 2.5mu\Bigl(\operatorname{Conv}\mkern 1.5mu\bigl(\mathcal{F}_{\mathrm{fus}}([\widetilde{F}_1,\ldots,\widetilde{F}_N]) + \widetilde{F}_r\bigr)\Bigr)
\label{eq:hfanet_reconstruction}
\end{equation}
where $\operatorname{Conv}$ is a $3\times 3$ convolutional reconstruction head and $\operatorname{Sigmoid}$ maps the prediction directly to the dataset's normalized linear HDR target range $[0,1]$.

\subsection{Training Objective}
\label{sec:training_objective}

Following standard multi-exposure HDR reconstruction protocols~\cite{kalantari2017deep}, both the predicted HDR image $\widehat{H}\in[0,1]$ and the normalized linear HDR target $H\in[0,1]$ are mapped into the perceptually compressed $\mu$-law domain as $\widehat{H}_{\mu}=T_{\mu}(\widehat{H})$ and $H_{\mu}=T_{\mu}(H)$, where
\begin{equation}
T_{\mu}(z) = \frac{\log(1+\mu z)}{\log(1+\mu)}, \qquad \mu = 5000
\label{eq:mu_law}
\end{equation}
We supervise the network with a combined $\ell_1$ reconstruction loss and VGG-16 perceptual loss~\cite{simonyan2015very,johnson2016perceptual}:
\begin{equation}
\mathcal{L} = \bigl\|\widehat{H}_{\mu} - H_{\mu}\bigr\|_1 + \lambda_p \sum_{\ell} \bigl\|\phi_{\ell}(\widehat{H}_{\mu}) - \phi_{\ell}(H_{\mu})\bigr\|_1
\label{eq:training_objective}
\end{equation}
where $\phi_{\ell}(\cdot)$ extracts multi-level feature maps from the \texttt{relu1\_2}, \texttt{relu2\_2}, \texttt{relu3\_3}, and \texttt{relu4\_3} layers of a pretrained VGG-16 network and $\lambda_p = 0.01$ across all experiments.

\section{Experiments}
\label{sec:experiments}

\subsection{Experimental Setup}
\label{sec:experimental_setup}

\paragraph{Datasets and evaluation protocols.}
We conduct quantitative evaluations on three standard paired multi-exposure HDR benchmarks: Kalantari's dataset~\cite{kalantari2017deep} (74 training / 15 test scenes), Tel's dataset~\cite{tel2023alignment} (108 training / 36 test scenes), and Hu's dataset~\cite{hu2020sensorrealistic} (85 training / 15 test scenes), following their standard train/test splits~\cite{li2025afunet}. We additionally perform qualitative comparisons on Sen's~\cite{sen2012robust} and Tursun's~\cite{tursun2016objective} datasets, which lack ground-truth HDR references.

We report PSNR and SSIM~\cite{wang2004ssim} in both the linear domain (PSNR-$l$, SSIM-$l$) and the $\mu$-law tone-mapped domain (PSNR-$\mu$, SSIM-$\mu$, with $\mu=5000$), together with HDR-VDP-2 (VDP-2)~\cite{mantiuk2011hdrvdp2}, a perceptually calibrated metric modeling human visual sensitivity across luminance ranges. All PSNR scores are computed with data range $1.0$ on the normalized HDR images and averaged across test scenes. Quantitative scores for competing methods under standard training in Tables~\ref{tab:kalantari_quantitative}--\ref{tab:hu_quantitative} are compiled directly from their original publications and established benchmark protocols~\cite{tel2023alignment,hu2024generating,li2025afunet,zhou2026sfi}, while HFANet and all HBS-trained variants are trained and evaluated in our codebase.

\paragraph{Implementation details.}
Following standard practice~\cite{li2025afunet}, we train on $128\times 128$ patches with random rotations and flips, and sample HBS factors online during training when enabled. All HFANet runs share identical optimization settings across the three benchmarks: 400 epochs on a single NVIDIA RTX~3090 GPU using Adam~\cite{kingma2015adam} ($(\beta_1,\beta_2)=(0.9,0.999)$), batch size 16, FP16 mixed precision, and cosine annealing~\cite{loshchilov2017sgdr} from $3\times 10^{-4}$ to $5\times 10^{-6}$. Additional experimental details and results are provided in Appendices~\ref{app:eval_protocols} and~\ref{app:qualitative}.

\subsection{Comparison with State-of-the-Art Methods}
\label{sec:sota_comparison}

We compare HFANet and HBS against representative dynamic HDR reconstruction methods spanning classical CNNs, GANs, Transformers, diffusion models, and deep unfolding frameworks: Kalantari~\cite{kalantari2017deep}, DeepHDR~\cite{wu2018deep}, AHDRNet~\cite{yan2019attention}, NHDRRNet~\cite{yan2020nonlocal}, HDR-GAN~\cite{niu2021hdr}, CA-ViT~\cite{liu2022contextaware}, SCTNet~\cite{tel2023alignment}, DiffHDR~\cite{yan2024toward}, LF-Diff~\cite{hu2024generating}, SAFNet~\cite{kong2024safnet}, AFUNet~\cite{li2025afunet}, and DDPF-PR~\cite{zhou2026sfi}. To test cross-architecture generality, we further integrate HBS into the training of CA-ViT, SCTNet, AFUNet, and HFANet.

\begin{table}[!t]
\centering
\caption{Quantitative comparison on Kalantari's dataset~\cite{kalantari2017deep}. In the standard block, the \swatch{top1}{\textbf{1st}}, \swatch{top2}{2nd}, and \swatch{top3}{3rd} results per metric are highlighted, whereas in the HBS block, the \swatch{top1}{\textbf{1st}} and \swatch{top2}{2nd} results are highlighted.}
\label{tab:kalantari_quantitative}
\footnotesize
\setlength{\tabcolsep}{3.8pt}
\begin{tabularx}{\columnwidth}{@{}Xccccc@{}}
\toprule
Method & PSNR-$\mu$ & PSNR-$l$ & SSIM-$\mu$ & SSIM-$l$ & VDP-2 \\
\midrule
Kalantari~\cite{kalantari2017deep} & 42.74 & 41.22 & 0.9877 & 0.9848 & 60.51 \\
DeepHDR~\cite{wu2018deep} & 41.64 & 40.91 & 0.9869 & 0.9858 & 60.50 \\
AHDRNet~\cite{yan2019attention} & 43.62 & 41.03 & 0.9900 & 0.9862 & 62.30 \\
NHDRRNet~\cite{yan2020nonlocal} & 42.41 & 41.08 & 0.9887 & 0.9861 & 61.21 \\
HDR-GAN~\cite{niu2021hdr} & 43.92 & 41.57 & 0.9905 & 0.9865 & 65.45 \\
CA-ViT~\cite{liu2022contextaware} & 44.32 & 42.18 & 0.9916 & 0.9884 & 66.03 \\
SCTNet~\cite{tel2023alignment} & 44.43 & 42.21 & 0.9918 & 0.9891 & 66.64 \\
DiffHDR~\cite{yan2024toward} & 44.11 & 41.73 & 0.9911 & 0.9885 & 65.52 \\
LF-Diff~\cite{hu2024generating} & 44.76 & 42.59 & 0.9919 & \second{0.9906} & 66.54 \\
SAFNet~\cite{kong2024safnet} & 44.66 & \first{43.18} & 0.9919 & 0.9901 & 66.69 \\
AFUNet~\cite{li2025afunet} & \third{44.91} & 42.59 & \second{0.9923} & \second{0.9906} & \third{66.75} \\
DDPF-PR~\cite{zhou2026sfi} & \second{44.93} & \third{42.61} & \third{0.9922} & \first{0.9908} & \second{66.78} \\
\textbf{HFANet (Ours)} & \first{45.03} & \second{42.84} & \first{0.9924} & 0.9902 & \first{66.82} \\
\midrule
\rowcolor{subheadbg}
\multicolumn{6}{c}{\textbf{Methods trained with HBS}} \\
\midrule
HBS-CA-ViT & 44.94 & 42.80 & 0.9921 & 0.9909 & 66.82 \\
HBS-SCTNet & 44.96 & 42.64 & 0.9921 & 0.9905 & 67.11 \\
HBS-AFUNet & \second{45.12} & \second{42.98} & \second{0.9924} & \second{0.9914} & \second{67.19} \\
\textbf{HBS-HFANet (Ours)} & \first{45.41} & \first{43.47} & \first{0.9925} & \first{0.9918} & \first{67.27} \\
\bottomrule
\end{tabularx}
\end{table}

\begin{table}[!t]
\centering
\caption{Quantitative comparison on Tel's dataset~\cite{tel2023alignment}. Highlighting follows Table~\ref{tab:kalantari_quantitative} (\swatch{top1}{\textbf{1st}}/\swatch{top2}{2nd}/\swatch{top3}{3rd} in the standard block, and \swatch{top1}{\textbf{1st}}/\swatch{top2}{2nd} in the HBS block).}
\label{tab:tel_quantitative}
\footnotesize
\setlength{\tabcolsep}{3.8pt}
\begin{tabularx}{\columnwidth}{@{}Xccccc@{}}
\toprule
Method & PSNR-$\mu$ & PSNR-$l$ & SSIM-$\mu$ & SSIM-$l$ & VDP-2 \\
\midrule
Kalantari~\cite{kalantari2017deep} & 40.05 & 43.37 & 0.9794 & 0.9924 & 67.09 \\
AHDRNet~\cite{yan2019attention} & 42.08 & 45.30 & 0.9837 & 0.9943 & 68.80 \\
NHDRRNet~\cite{yan2020nonlocal} & 36.68 & 39.61 & 0.9590 & 0.9853 & 65.41 \\
HDR-GAN~\cite{niu2021hdr} & 41.71 & 44.87 & 0.9832 & 0.9949 & 69.57 \\
CA-ViT~\cite{liu2022contextaware} & 42.39 & 46.35 & 0.9844 & 0.9948 & 69.23 \\
SCTNet~\cite{tel2023alignment} & 42.55 & 47.51 & 0.9850 & 0.9952 & 70.66 \\
DiffHDR~\cite{yan2024toward} & 42.18 & 45.63 & 0.9841 & 0.9946 & 69.88 \\
SAFNet~\cite{kong2024safnet} & 42.68 & 47.46 & 0.9792 & 0.9955 & 68.16 \\
AFUNet~\cite{li2025afunet} & \third{43.31} & \third{47.83} & \third{0.9876} & \second{0.9959} & \first{71.08} \\
DDPF-PR~\cite{zhou2026sfi} & \second{43.49} & \first{48.25} & \second{0.9878} & \first{0.9961} & \third{70.96} \\
\textbf{HFANet (Ours)} & \first{43.54} & \second{48.24} & \first{0.9881} & \third{0.9957} & \second{70.99} \\
\midrule
\rowcolor{subheadbg}
\multicolumn{6}{c}{\textbf{Methods trained with HBS}} \\
\midrule
HBS-CA-ViT & 43.08 & 47.34 & \second{0.9879} & 0.9955 & 70.74 \\
HBS-SCTNet & 43.19 & 47.75 & 0.9868 & \second{0.9960} & 71.16 \\
HBS-AFUNet & \second{43.44} & \second{48.40} & 0.9876 & \second{0.9960} & \second{71.28} \\
\textbf{HBS-HFANet (Ours)} & \first{43.71} & \first{48.77} & \first{0.9884} & \first{0.9964} & \first{71.31} \\
\bottomrule
\end{tabularx}
\end{table}

\begin{table}[!t]
\centering
\caption{Quantitative comparison on Hu's dataset~\cite{hu2020sensorrealistic}. Highlighting follows Table~\ref{tab:kalantari_quantitative} (\swatch{top1}{\textbf{1st}}/\swatch{top2}{2nd}/\swatch{top3}{3rd} in the standard block, and \swatch{top1}{\textbf{1st}}/\swatch{top2}{2nd} in the HBS block).}
\label{tab:hu_quantitative}
\footnotesize
\setlength{\tabcolsep}{3.8pt}
\begin{tabularx}{\columnwidth}{@{}Xccccc@{}}
\toprule
Method & PSNR-$\mu$ & PSNR-$l$ & SSIM-$\mu$ & SSIM-$l$ & VDP-2 \\
\midrule
Kalantari~\cite{kalantari2017deep} & 41.60 & 43.76 & 0.9914 & 0.9938 & 72.94 \\
DeepHDR~\cite{wu2018deep} & 41.13 & 41.20 & 0.9870 & 0.9941 & 70.82 \\
AHDRNet~\cite{yan2019attention} & 45.76 & 49.22 & 0.9956 & 0.9980 & 75.04 \\
NHDRRNet~\cite{yan2020nonlocal} & 45.15 & 48.75 & 0.9956 & 0.9981 & 74.86 \\
HDR-GAN~\cite{niu2021hdr} & 45.86 & 49.14 & 0.9945 & 0.9989 & 75.19 \\
CA-ViT~\cite{liu2022contextaware} & 48.10 & 51.17 & 0.9947 & 0.9989 & 77.12 \\
SCTNet~\cite{tel2023alignment} & 48.10 & 51.14 & 0.9963 & 0.9991 & 77.14 \\
DiffHDR~\cite{yan2024toward} & 48.03 & 50.23 & 0.9954 & 0.9989 & 76.22 \\
LF-Diff~\cite{hu2024generating} & 48.74 & 52.10 & \third{0.9968} & \first{0.9993} & 77.35 \\
SAFNet~\cite{kong2024safnet} & 47.18 & 49.35 & 0.9951 & 0.9990 & 76.83 \\
AFUNet~\cite{li2025afunet} & \third{48.83} & \third{52.13} & \third{0.9968} & 0.9991 & \third{77.44} \\
DDPF-PR~\cite{zhou2026sfi} & \second{48.86} & \second{52.42} & \second{0.9969} & \second{0.9992} & \second{77.46} \\
\textbf{HFANet (Ours)} & \first{49.05} & \first{52.69} & \first{0.9970} & \second{0.9992} & \first{77.49} \\
\midrule
\rowcolor{subheadbg}
\multicolumn{6}{c}{\textbf{Methods trained with HBS}} \\
\midrule
HBS-CA-ViT & 48.48 & 51.82 & 0.9969 & 0.9991 & 77.41 \\
HBS-SCTNet & 48.61 & 52.08 & 0.9968 & \first{0.9992} & 77.64 \\
HBS-AFUNet & \second{48.97} & \second{52.53} & \second{0.9970} & \first{0.9992} & \first{78.01} \\
\textbf{HBS-HFANet (Ours)} & \first{49.21} & \first{52.61} & \first{0.9971} & \first{0.9992} & \second{77.93} \\
\bottomrule
\end{tabularx}
\end{table}

\begin{table}[!t]
\centering
\caption{Ablation of HBS on Kalantari's dataset~\cite{kalantari2017deep}. Top block: synthesis routes (A--C), foreground synthesis ($Fg$), and conditional sampling (Cond.). Bottom block: disabling one imaging level at a time with Routes~A--C and $Fg$ retained.}
\label{tab:hbs_ablation}
\scriptsize
\setlength{\tabcolsep}{1.8pt}
\begin{tabular*}{\columnwidth}{@{\extracolsep{\fill}}lccccccccc@{}}
\toprule
Variant & A & B & C & $Fg$ & Cond. & PSNR-$\mu$ & PSNR-$l$ & SSIM-$\mu$ & SSIM-$l$ \\
\midrule
A only & \cmark & & & & & 45.03 & 42.84 & 0.9924 & 0.9902 \\
w/o B & \cmark & & \cmark & \cmark & \cmark & 45.09 & 43.24 & 0.9923 & 0.9912 \\
w/o C & \cmark & \cmark & & \cmark & \cmark & 45.34 & 43.35 & 0.9923 & 0.9916 \\
w/o $Fg$ & \cmark & \cmark & \cmark & & \cmark & 45.19 & 43.22 & 0.9925 & 0.9915 \\
Independent & \cmark & \cmark & \cmark & \cmark & & 45.26 & 43.43 & 0.9924 & 0.9914 \\
\rowcolor{ourrow}
\textbf{Full HBS} & \cmark & \cmark & \cmark & \cmark & \cmark & 45.41 & 43.47 & 0.9925 & 0.9918 \\
\midrule
\rowcolor{subheadbg}
\multicolumn{10}{c}{\textbf{Disabling one imaging level (Routes A+B+C and $Fg$ retained)}} \\
\midrule
w/o Bracket-level & \multicolumn{5}{c}{---} & 45.31 & 43.22 & 0.9926 & 0.9918 \\
w/o Frame-level & \multicolumn{5}{c}{---} & 45.29 & 43.28 & 0.9923 & 0.9914 \\
w/o Spatial-level & \multicolumn{5}{c}{---} & 45.34 & 43.48 & 0.9925 & 0.9916 \\
\bottomrule
\end{tabular*}
\end{table}

\paragraph{Quantitative comparison.}
Tables~\ref{tab:kalantari_quantitative}--\ref{tab:hu_quantitative} report quantitative results on Kalantari's, Tel's, and Hu's datasets. Under standard paired training, HFANet achieves the highest PSNR-$\mu$ and SSIM-$\mu$ across all three benchmarks, outperforming earlier CNN/GAN baselines such as AHDRNet and HDR-GAN by $1.1$--$3.3$~dB in PSNR-$\mu$ while also surpassing recent Transformer and unfolding models including AFUNet and DDPF-PR. It further obtains the highest PSNR-$l$ on Hu's dataset ($52.69$~dB) and the highest HDR-VDP-2 on Kalantari's ($66.82$) and Hu's ($77.49$) datasets, while ranking second in PSNR-$l$ on Kalantari's and Tel's datasets.

Training with HBS consistently improves performance across architectures and datasets. For HFANet, HBS boosts PSNR-$\mu$ across all three benchmarks ($+0.38$~dB on Kalantari's, $+0.17$~dB on Tel's, and $+0.16$~dB on Hu's dataset), achieving the best overall performance across benchmarks, including top scores on all five metrics on both Kalantari's and Tel's datasets. Crucially, HBS also consistently improves CA-ViT, SCTNet, and AFUNet across all three datasets, with PSNR-$\mu$ gains ranging from $+0.13$ to $+0.69$~dB. These consistent improvements verify that HBS provides broadly beneficial training supervision across diverse HDR reconstruction backbones rather than being tailored solely to HFANet.

\begin{figure*}[!t]
\centering
\includegraphics[width=0.98\textwidth]{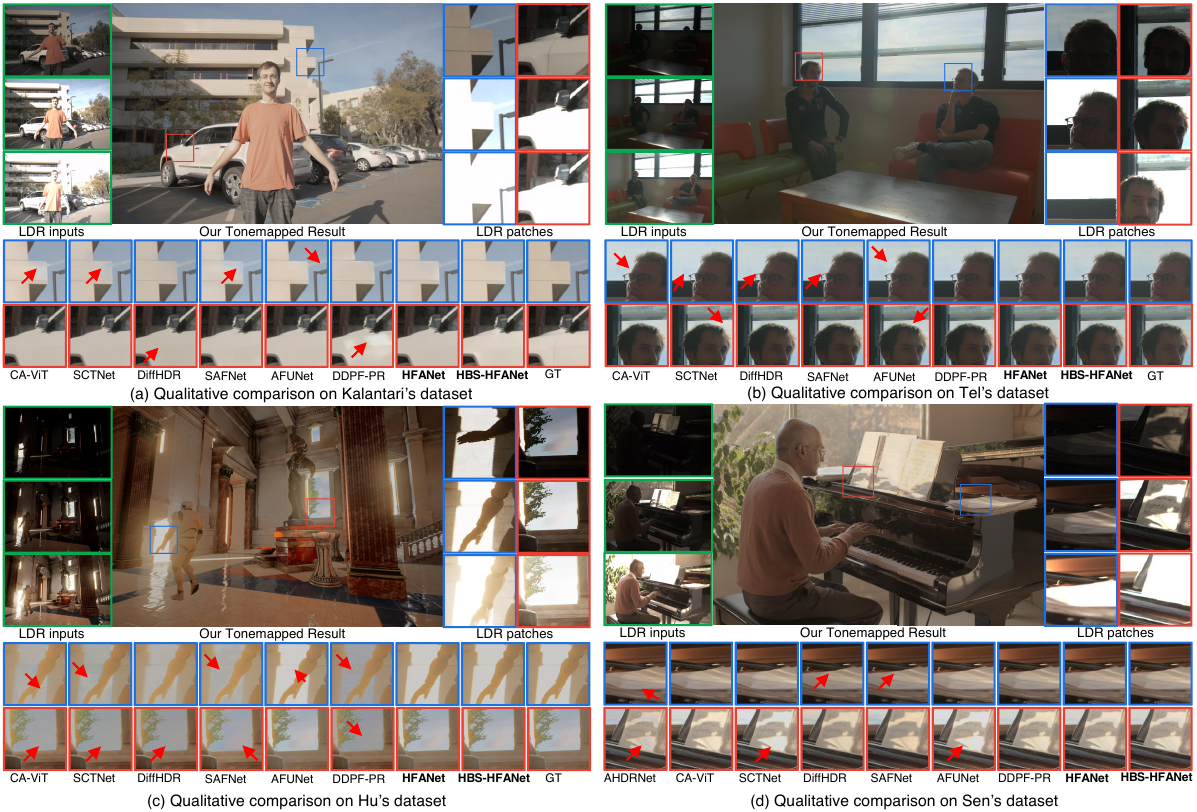}
\caption{Qualitative comparisons on (a)~Kalantari's~\cite{kalantari2017deep}, (b)~Tel's~\cite{tel2023alignment}, (c)~Hu's~\cite{hu2020sensorrealistic}, and (d)~Sen's~\cite{sen2012robust} datasets. HFANet and HBS-HFANet suppress ghosting and color bleeding while preserving sharp boundaries under severe saturation and motion.}
\label{fig:standard_qualitative}
\end{figure*}

\begin{figure*}[!t]
\centering
\includegraphics[width=\textwidth]{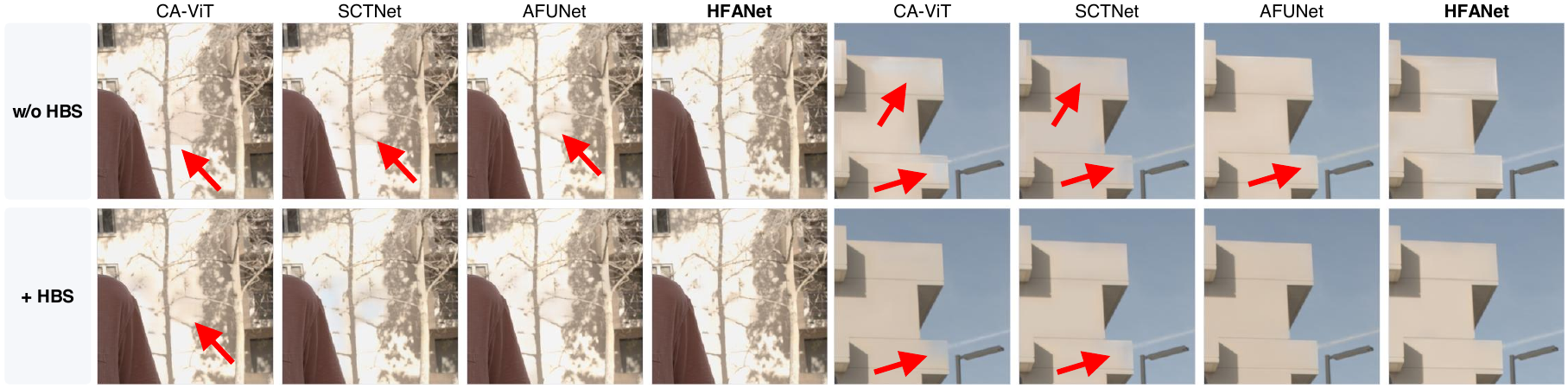}
\caption{Paired qualitative comparisons on Kalantari's dataset~\cite{kalantari2017deep} before and after enabling HBS across four backbones: CA-ViT~\cite{liu2022contextaware}, SCTNet~\cite{tel2023alignment}, AFUNet~\cite{li2025afunet}, and HFANet. Upper and lower rows show the identical architecture trained without and with HBS under matched crop coordinates and Reinhard tone-mapping settings~\cite{reinhard2002photographic}.}
\label{fig:hbs_paired_qualitative}
\end{figure*}

\paragraph{Qualitative comparison.}
Figures~\ref{fig:first_page} and~\ref{fig:standard_qualitative} present qualitative comparisons on Kalantari's, Tel's, Hu's, and Sen's datasets. In challenging regions where severe saturation, underexposure, and foreground motion co-occur, competing methods frequently suffer from ghosting, color distortion, or blurred object edges. HFANet suppresses misleading auxiliary content more cleanly while preserving fine structures, and training with HBS further reduces residual artifacts near clipped highlights and moving boundaries.

Figure~\ref{fig:hbs_paired_qualitative} isolates the visual effect of HBS across four distinct backbones (CA-ViT, SCTNet, AFUNet, and HFANet) under matched test crops and Reinhard tone mapping~\cite{reinhard2002photographic}, varying only the training-data pipeline. Across all four architectures, HBS visibly improves boundary continuity and suppresses localized ghosting near saturated and motion-sensitive regions, corroborating the quantitative gains in Tables~\ref{tab:kalantari_quantitative}--\ref{tab:hu_quantitative}.

\subsection{Ablation Studies}
\label{sec:ablation_studies}

We perform controlled ablations on Kalantari's dataset~\cite{kalantari2017deep} to evaluate both the synthesis design of HBS (with HFANet fixed) and the architectural components of HFANet (under standard paired training without HBS).

\subsubsection{HBS Design and Hierarchical Structure}
\label{sec:hbs_ablation}

HBS integrates three construction routes (original captures A, exposure bracket re-rendering B, and HDR-to-bracket rendering C) together with radiance-domain foreground synthesis ($Fg$) and hierarchical conditional sampling, both enabled by default for Routes~B and~C. To separate broader factor coverage from hierarchical conditional dependencies, we evaluate an independent sampling variant that retains the same factor set and rendering order as Full HBS, while sampling each capture factor independently from fixed distributions rather than conditioning across levels. We further disable the capture factors of one imaging level at a time (bracket-level ISP variation, frame-level exposure/motion/blur perturbations, or spatial-level local radiance modulation and signal-dependent noise) while keeping Routes~A--C and $Fg$ active so that the spatial-level ablation isolates illumination and noise effects from the \textit{w/o $Fg$} variant.

As reported in Table~\ref{tab:hbs_ablation}, Full HBS improves over A-only training by $+0.38$~dB in PSNR-$\mu$ and $+0.63$~dB in PSNR-$l$. Removing any synthesis route or foreground synthesis $Fg$ consistently lowers performance, with Route~B and $Fg$ contributing the largest gains. Furthermore, while independent sampling already improves over A-only training through broader multi-factor coverage, preserving hierarchical conditional dependencies yields a further $+0.15$~dB gain in PSNR-$\mu$. Similarly, disabling any individual imaging level (bracket, frame, or spatial) consistently lowers overall performance, confirming that all three levels provide complementary supervision.

\subsubsection{HFANet Architecture and Context Hierarchy}
\label{sec:hfanet_ablation}

To validate our architectural choices under standard training, we replace alternating local--global attention with local-only or global-only blocks, remove HFAM or its brightness prior, replace the adaptive dictionary with a parameter-matched convolutional adapter, and individually remove each of the three hierarchical context branches in HFAM (spatial, frame-relative, and bracket-shared).

\begin{table}[!t]
\centering
\caption{Comprehensive ablation of HFANet on Kalantari's dataset~\cite{kalantari2017deep} under standard paired training (without HBS). Top block: attention fusion and HFAM components. Bottom block: individual hierarchical conditioning representations inside HFAM.}
\label{tab:hfanet_ablation}
\footnotesize
\setlength{\tabcolsep}{3.0pt}
\begin{tabular*}{\columnwidth}{@{\extracolsep{\fill}}lcccc@{}}
\toprule
Variant & PSNR-$\mu$ & PSNR-$l$ & SSIM-$\mu$ & SSIM-$l$ \\
\midrule
\rowcolor{ourrow}
\textbf{Full HFANet} & 45.03 & 42.84 & 0.9924 & 0.9902 \\
Local-only & 44.57 & 42.40 & 0.9918 & 0.9894 \\
Global-only & 44.74 & 42.43 & 0.9922 & 0.9902 \\
w/o HFAM & 44.87 & 42.73 & 0.9922 & 0.9900 \\
w/o brightness prior & 44.94 & 42.77 & 0.9922 & 0.9902 \\
w/o adaptive dictionary & 44.96 & 42.68 & 0.9923 & 0.9902 \\
\midrule
w/o spatial rep. & 45.00 & 42.68 & 0.9925 & 0.9906 \\
w/o frame-relative rep. & 44.99 & 42.69 & 0.9925 & 0.9907 \\
w/o bracket context & 45.01 & 42.68 & 0.9924 & 0.9905 \\
\bottomrule
\end{tabular*}
\end{table}

As shown in Table~\ref{tab:hfanet_ablation}, alternating local--global attention substantially outperforms both local-only and global-only fusion, confirming the complementarity of fine-grained window attention and image-wide linear attention. Adding HFAM further improves reconstruction quality over the fusion backbone alone, and removing either its brightness prior or adaptive dictionary lowers both PSNR-$\mu$ and PSNR-$l$. Likewise, removing any single hierarchical context branch consistently reduces PSNR performance, most noticeably in linear PSNR-$l$, verifying that spatial, frame-relative, and bracket-shared cues jointly enhance feature adaptation.

\subsection{Further Analysis}
\label{sec:further_analysis}

\subsubsection{Comparison with Synthetic-Data Pretraining}
\label{sec:s2r_comparison}

Most existing noise/blur HDR synthesis methods evaluate on modified synthetic restoration benchmarks, precluding direct comparison under standard HDR protocols. S2R-HDR~\cite{wang2026s2r} offers a relevant cross-paper reference: it renders exposure brackets from 24,000 Unreal Engine~5 HDR scenes with synthetic Gaussian noise for large-scale pretraining prior to real-data fine-tuning. Table~\ref{tab:s2r_comparison} compares SCTNet on Tel's dataset under S2R-HDR pretraining + fine-tuning (without test-time adapters, as reported in~\cite{wang2026s2r}) against online HBS training within Tel's training set alone. Without external 3D scene rendering or architectural adapters, HBS achieves nearly identical PSNR-$\mu$ ($43.19$ vs.\ $43.22$~dB) while outperforming S2R-HDR fine-tuning by $+0.47$~dB in linear PSNR-$l$ ($47.75$ vs.\ $47.28$~dB). The two paradigms are naturally complementary: S2R-HDR expands scene geometry and lighting sources offline, whereas HBS enriches coupled imaging variations online within existing target-domain pairs.

\begin{table}[!t]
\centering
\caption{Cross-paper comparison with synthetic-data pretraining (S2R-HDR~\cite{wang2026s2r}, without adapters) using SCTNet~\cite{tel2023alignment} on Tel's dataset.}
\label{tab:s2r_comparison}
\footnotesize
\setlength{\tabcolsep}{2.2pt}
\begin{tabular*}{\columnwidth}{@{\extracolsep{\fill}}lcccc@{}}
\toprule
Training Strategy (SCTNet) & PSNR-$\mu$ & PSNR-$l$ & SSIM-$\mu$ & SSIM-$l$ \\
\midrule
Standard Tel training~\cite{tel2023alignment} & 42.55 & 47.51 & 0.9850 & 0.9952 \\
S2R-HDR pretrain + Tel FT~\cite{wang2026s2r} & \textbf{43.22} & 47.28 & \textbf{0.9872} & \textbf{0.9961} \\
\rowcolor{ourrow}
\textbf{HBS (online, Tel only)} & 43.19 & \textbf{47.75} & 0.9868 & 0.9960 \\
\bottomrule
\end{tabular*}
\end{table}

\subsubsection{Visualization and Analysis of Feature Adaptation}
\label{sec:hfam_analysis}

\begin{figure*}[!t]
\centering
\includegraphics[width=\textwidth]{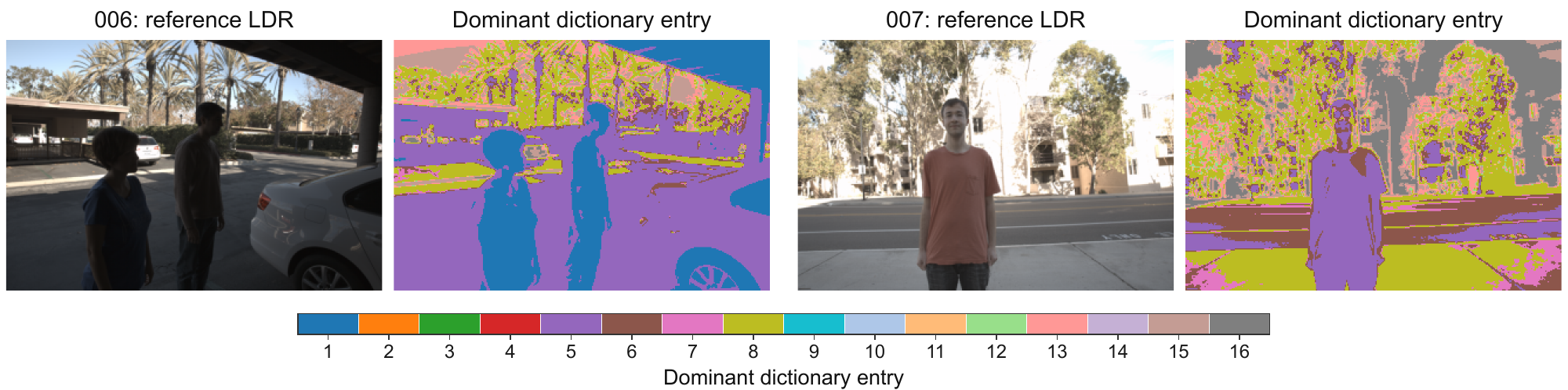}
\caption{Reference-frame HFAM routing visualizations on Kalantari's test set~\cite{kalantari2017deep}. Each pair shows the reference LDR input and the spatially dominant dictionary entry $\widehat{k}_2(x)$ under a shared categorical colormap.}
\label{fig:hfam_routing_examples}
\end{figure*}

\begin{figure}[!t]
\centering
\includegraphics[width=\columnwidth]{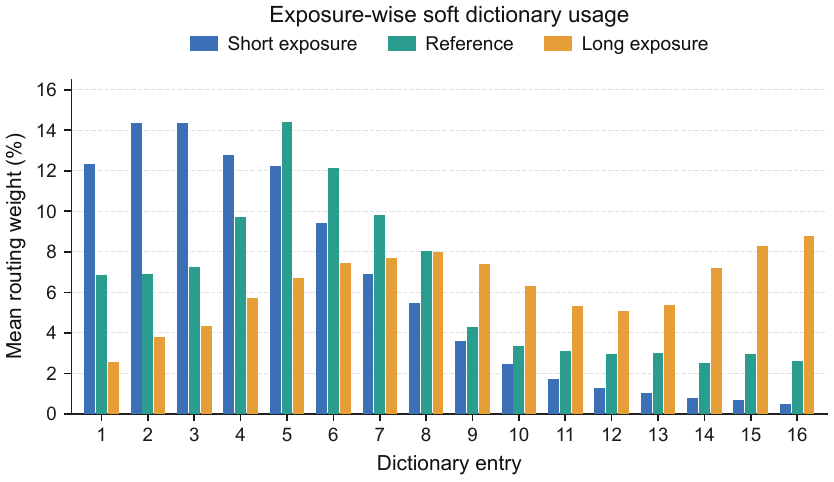}
\caption{Mean soft dictionary routing weights across the three exposures, aggregated over all full-resolution pixels in Kalantari's test scenes.}
\label{fig:hfam_routing_statistics}
\end{figure}

To inspect how HFAM adapts features across exposures and scene structures, we visualize the dominant dictionary entry $\widehat{k}_2(x)=\arg\max_k \alpha_{2,k}(x)$ and aggregate mean soft routing weights across Kalantari's test set. As shown in Fig.~\ref{fig:hfam_routing_examples}, the routing maps partition each scene into spatially coherent shadow, mid-tone, and highlight regions cleanly aligned with object boundaries, indicating that HFAM combines exposure awareness with local structural adaptation. Moreover, Fig.~\ref{fig:hfam_routing_statistics} shows that dictionary usage remains well-distributed across entries rather than collapsing to a single basis, with different exposures shifting their routing weights toward distinct yet overlapping subsets of entries. This indicates that brightness cues softly guide dictionary selection alongside local feature context.

\subsubsection{Region-Wise Evaluation across Bracket Brightness}
\label{sec:bracket_brightness_analysis}

To evaluate where HBS delivers its largest gains across brightness regimes, we partition Kalantari's test pixels into four globally fixed quantile intervals from bracket-maximum luminance using shared masks for both models and compare per-region PSNR-$\mu$ in Table~\ref{tab:bracket_brightness_regions}. While HBS leaves the lower $60\%$ interval nearly unchanged ($+0.01$~dB), its improvement grows monotonically from $+0.10$ and $+0.27$~dB to $+0.61$~dB in the top $15\%$ highlight interval. This confirms greater improvement in high-luminance regions, where highlight content is largely truncated by clipping, rather than merely fitting well-observed mid-tones.

\begin{table}[!t]
\centering
\caption{Regional PSNR-$\mu$ (dB) on Kalantari's test set across globally fixed bracket-maximum luminance quantiles.}
\label{tab:bracket_brightness_regions}
\footnotesize
\setlength{\tabcolsep}{2.4pt}
\begin{tabular*}{\columnwidth}{@{\extracolsep{\fill}}lccccc@{}}
\toprule
Method & $[0,.60)$ & $[.60,.70)$ & $[.70,.85)$ & $[.85,1]$ & All \\
\midrule
HFANet & 47.66 & 47.29 & 44.31 & 42.14 & 45.03 \\
HBS-HFANet & 47.67 & 47.39 & 44.58 & 42.75 & 45.41 \\
$\Delta$ (dB) & +0.01 & +0.10 & +0.27 & \textbf{+0.61} & +0.38 \\
\bottomrule
\end{tabular*}
\end{table}

\subsubsection{Computational Efficiency}
\label{sec:efficiency}

\begin{table*}[!t]
\centering
\caption{Computational efficiency comparison across CNN-based, generative, and ViT-based HDR methods measured on a single NVIDIA RTX~3090 GPU. FLOPs are computed on $128\times 128$ input patches, and runtime is measured on full-resolution Kalantari test images ($1000\times 1500$).}
\label{tab:efficiency}
\footnotesize
\setlength{\tabcolsep}{4pt}
\begin{tabular*}{\textwidth}{@{\extracolsep{\fill}}lccccccccc@{}}
\toprule
\multirow{2}{*}{Metric}
  & \multicolumn{2}{c}{CNN-based}
  & \multicolumn{2}{c}{Generative}
  & \multicolumn{5}{c}{ViT-based} \\
\cmidrule(lr){2-3} \cmidrule(lr){4-5} \cmidrule(lr){6-10}
  & AHDRNet & SAFNet & HDR-GAN & DiffHDR & CA-ViT & SCTNet & AFUNet & DDPF-PR & \cellcolor{ourrow}\textbf{HFANet} \\
\midrule
Params (M) & 1.515 & 1.121 & 2.557 & 75.605 & 1.222 & 0.995 & 1.162 & 5.270 & \cellcolor{ourrow}\textbf{0.889} \\
FLOPs (G) & 23.706 & 10.571 & \textbf{7.941} & 1284.375 & 21.541 & 18.663 & 22.026 & 83.925 & \cellcolor{ourrow}15.929 \\
Time (s) & 0.189 & \textbf{0.112} & 0.176 & 290.223 & 5.580 & 7.491 & 8.751 & 1.939 & \cellcolor{ourrow}1.742 \\
\bottomrule
\end{tabular*}
\end{table*}

Table~\ref{tab:efficiency} compares parameter count, FLOPs (on $128\times 128$ input patches), and inference runtime measured on full-resolution $1000\times 1500$ Kalantari test images using a single NVIDIA RTX~3090 GPU. HFANet uses only $0.889\text{M}$ parameters (the fewest among all compared CNN, generative, and ViT-based methods), requires fewer FLOPs ($15.929\text{G}$) than most competing models, and achieves the fastest runtime ($1.742\text{s}$) among ViT-based architectures. Because HBS operates exclusively during training, HBS-HFANet incurs zero additional inference overhead.

\subsubsection{Learning with Limited Paired Data}
\label{sec:limited_data}

To examine paired-data efficiency, we train HFANet with and without HBS on fixed scene-level subsets comprising $25\%$, $50\%$, $75\%$, and $100\%$ of Kalantari's training set under identical optimization settings. As reported in Table~\ref{tab:limited_data}, HBS yields consistent gains of $+0.38$ to $+0.60$~dB across every data regime. Notably, with only $75\%$ of the paired training scenes (56 scenes), HBS-HFANet reaches $45.05$~dB, matching full-dataset HFANet ($45.03$~dB) and surpassing prior methods trained on all 74 scenes.

\begin{table}[!t]
\centering
\caption{PSNR-$\mu$ (dB) of HFANet with and without HBS across scene-level subsets of Kalantari's training set.}
\label{tab:limited_data}
\footnotesize
\setlength{\tabcolsep}{3.5pt}
\begin{tabular*}{\columnwidth}{@{\extracolsep{\fill}}ccccc@{}}
\toprule
Training Fraction & Scenes & HFANet & HBS-HFANet & $\Delta$ (dB) \\
\midrule
25\% & 19 & 43.37 & 43.85 & +0.48 \\
50\% & 37 & 44.32 & 44.92 & +0.60 \\
75\% & 56 & 44.67 & 45.05 & +0.38 \\
100\% & 74 & 45.03 & 45.41 & +0.38 \\
\bottomrule
\end{tabular*}
\end{table}

\newpage
\section{Conclusion}
\label{sec:conclusion}

We presented a unified framework combining hierarchical data synthesis and feature adaptation for robust multi-exposure HDR reconstruction. At the data level, Hierarchical Bracket Synthesis (HBS) models capture variations across bracket, frame, and spatial levels with conditional dependencies and target-consistent supervision, generating diverse yet coherent paired LDR--HDR training brackets online. Complementing this data design through a shared hierarchical organization, the Hierarchical Feature Adaptation Network (HFANet) adapts shallow exposure features using spatially varying, frame-relative, and bracket-shared contexts via compact frame-specific dictionaries before alignment-free local--global fusion. Extensive experiments across multiple HDR benchmarks demonstrate that HBS consistently benefits representative reconstruction architectures, while HFANet achieves state-of-the-art reconstruction quality with relatively low parameter and computational cost.

\clearpage
\bibliographystyle{IEEEtranN}
{\small\setlength{\bibsep}{2.2pt plus 0.5pt}\bibliography{references}}

\clearpage
\appendix
\counterwithin{figure}{section}
\counterwithin{table}{section}
\counterwithin{equation}{section}

\section{Detailed Implementation of HBS}
\label{app:hbs_details}

Section~\ref{sec:hbs} formulates HBS through a continuous, imaging-inspired hierarchical model. Because paired HDR datasets provide three captured LDR exposures $\{I_i\}_{i=1}^{3}$ and a linear-domain HDR reference $H$ rather than time-resolved dynamic scene radiance, we instantiate HBS using discrete operators that preserve the cross-level dependencies and supervision consistency of the conceptual formulation. Throughout this appendix, we consider a three-frame bracket ($N=3$, middle reference frame $r=2$) with dataset-provided LDR exposures $\{I_i\}_{i=1}^{3}$, nominal log-scale EV offsets $\{v_i\}_{i=1}^{3}$, and relative exposure scales $t_i = 2^{v_i}$.

\subsection{Bracket-Level Sampling}
\label{app:hbs_bracket}

The bracket-level state $\mathbf{b}=\{\boldsymbol{\psi}, c_{\mathrm{dyn}}\}$ specifies the shared ISP mapping $\boldsymbol{\psi}=\{\gamma', G_{\mathrm{wb}}\}$ and the bounded frame-level dynamic ranges $c_{\mathrm{dyn}}$ (see Table~\ref{tab:app_frame_params}). When white-balance sampling is active, we sample $\delta_{\mathrm{wb}}\sim\mathcal{U}(-0.10, 0.10)$ and construct the shared diagonal gain matrix:
\begin{equation}
G_{\mathrm{wb}} = \operatorname{diag}\bigl(1+\delta_{\mathrm{wb}},\, 1,\, 1-\delta_{\mathrm{wb}}\bigr)
\label{eq:app_wb}
\end{equation}
The same $G_{\mathrm{wb}}$ is shared across all exposures in the bracket. The shared power-law ISP mapping~\cite{grossberg2003response,robidoux2021hdrpipeline} is implemented as
\begin{equation}
\mathcal{P}_{\boldsymbol{\psi}}(S) = \Bigl[\bigl[G_{\mathrm{wb}} S\bigr]_{0}^{1}\Bigr]^{1/\gamma'}
\label{eq:app_isp}
\end{equation}
where $[\cdot]_{0}^{1}$ denotes clipping to $[0,1]$. When response sampling is active, the gamma exponent is drawn from $\gamma'\sim\mathcal{U}(2.0, 2.4)$ around the nominal default $\gamma_0=2.2$, while $G_{\mathrm{wb}}$ defaults to $\mathbf{I}_{3\times 3}$ when white-balance sampling is inactive (Table~\ref{tab:app_bracket_params}).

\begin{table}[!htbp]
\centering
\caption{Bracket-level parameters shared across all exposures in a synthesized stack.}
\label{tab:app_bracket_params}
\footnotesize
\setlength{\tabcolsep}{3pt}
\begin{tabular*}{\columnwidth}{@{\extracolsep{\fill}}lp{0.65\columnwidth}@{}}
\toprule
Variable & Discrete realization \\
\midrule
Nominal EVs & Dataset metadata ($t_i = 2^{v_i}$). \\
Response $\gamma'$ & $\mathcal{U}(2.0, 2.4)$ when active (nominal default $2.2$). \\
WB offset $\delta_{\mathrm{wb}}$ & $\mathcal{U}(-0.10, 0.10)$ when active ($0$ otherwise). \\
Output encoding & Clipping to $[0,1]$, gamma encoding, and 16-bit discretization. \\
\bottomrule
\end{tabular*}
\end{table}

\subsection{Frame-Level Sampling}
\label{app:hbs_frame}

Frame-level sampling introduces relative exposure perturbations and handheld camera motion to non-reference exposures while keeping the reference frame anchored ($\rho_2=1$, $\Delta_2=(0,0)$). Because paired HDR benchmarks provide only nominal EV offsets $\{v_i\}$ without calibrated shutter-duration $T_i$ or sensor-gain $g_i$ metadata, the conceptual exposure--gain ratio in Eq.~\eqref{eq:hbs_exposure} is approximated in the discrete implementation by directly sampling a bounded linear-domain relative exposure factor $\rho_i = 2^{\epsilon_i}$ (equivalently, an EV-space deviation $\epsilon_i = \log_2 \rho_i$) for a randomly selected non-reference frame ($i\in\{1,3\}$, see Table~\ref{tab:app_frame_params})~\cite{hasinoff2010noiseoptimal,xu2025adaptiveae}.

Inter-frame camera displacement is modeled by an integer translation $\Delta_i = (d_i^x, d_i^y)$ applied with reflection padding:
\begin{equation}
E_i^{\Delta}(x) = \mathcal{W}_{\Delta_i}(E_i)(x) = E_i(x + \Delta_i)
\label{eq:app_translation}
\end{equation}
Intra-exposure motion blur is discretized as convolution with a normalized line kernel $\kappa_i$ whose orientation aligns with the sampled motion vector $\Delta_i$:
\begin{equation}
\widehat{E}_i = \kappa_i * E_i^{\Delta}
\label{eq:app_blur}
\end{equation}
where $\kappa_i$ reduces to a Dirac impulse when motion blur is inactive.

\begin{table}[!htbp]
\centering
\caption{Frame-level sampling configurations relative to the nominal input bracket.}
\label{tab:app_frame_params}
\footnotesize
\setlength{\tabcolsep}{3pt}
\begin{tabular*}{\columnwidth}{@{\extracolsep{\fill}}lp{0.64\columnwidth}@{}}
\toprule
Variable & Discrete realization \\
\midrule
Short-frame scale $\rho_1$ & $\mathcal{U}(0.85, 0.95)$. \\
Long-frame scale $\rho_3$ & $\mathcal{U}(1.05, 1.20)$. \\
Blur kernel $\kappa_i$ & Normalized line kernel oriented along $\Delta_i$. \\
\bottomrule
\end{tabular*}
\end{table}

\begin{figure*}[!t]
  \centering
  \begin{subfigure}{0.88\textwidth}
    \centering
    \includegraphics[width=\textwidth]{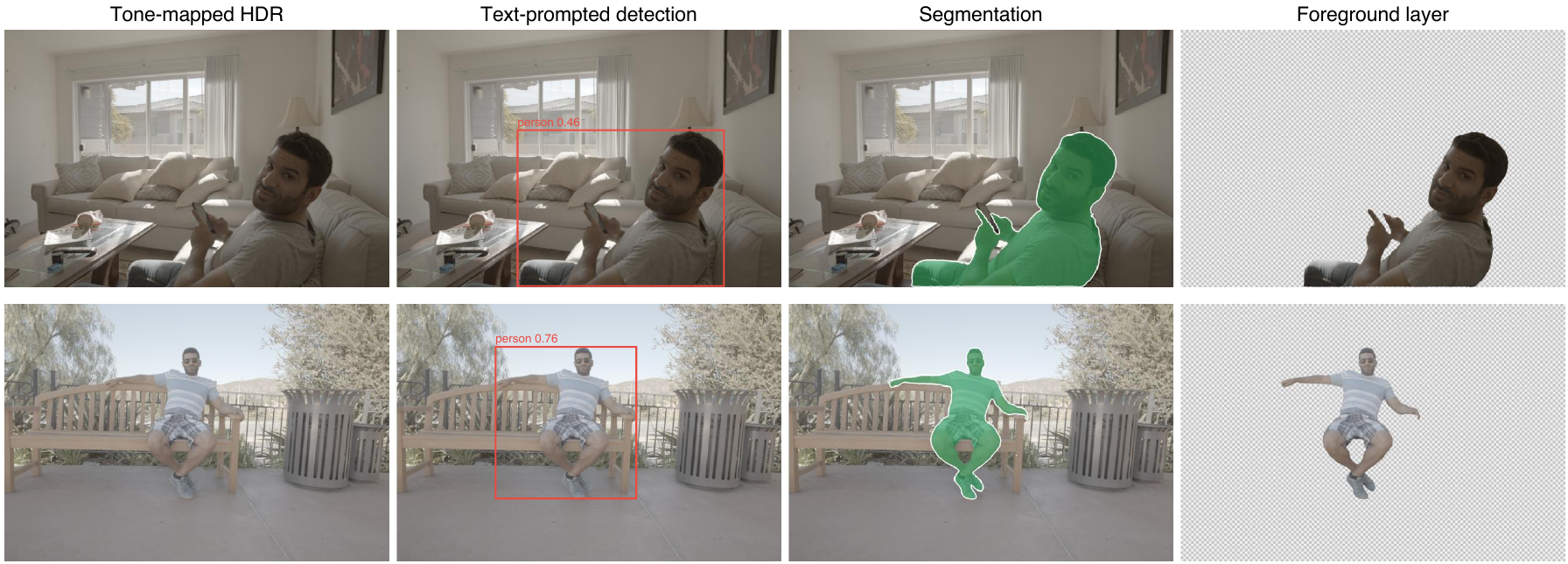}
    \caption{Offline foreground-bank construction on the training split: tone-mapped HDR reference, text-prompted Grounding DINO detection, SAM~2 segmentation with morphological refinement, and extracted linear-radiance foreground layer.}
    \label{fig:app_hbs_fg_extraction}
  \end{subfigure}
  \vspace{1.0mm}
  \begin{subfigure}{0.88\textwidth}
    \centering
    \includegraphics[width=\textwidth]{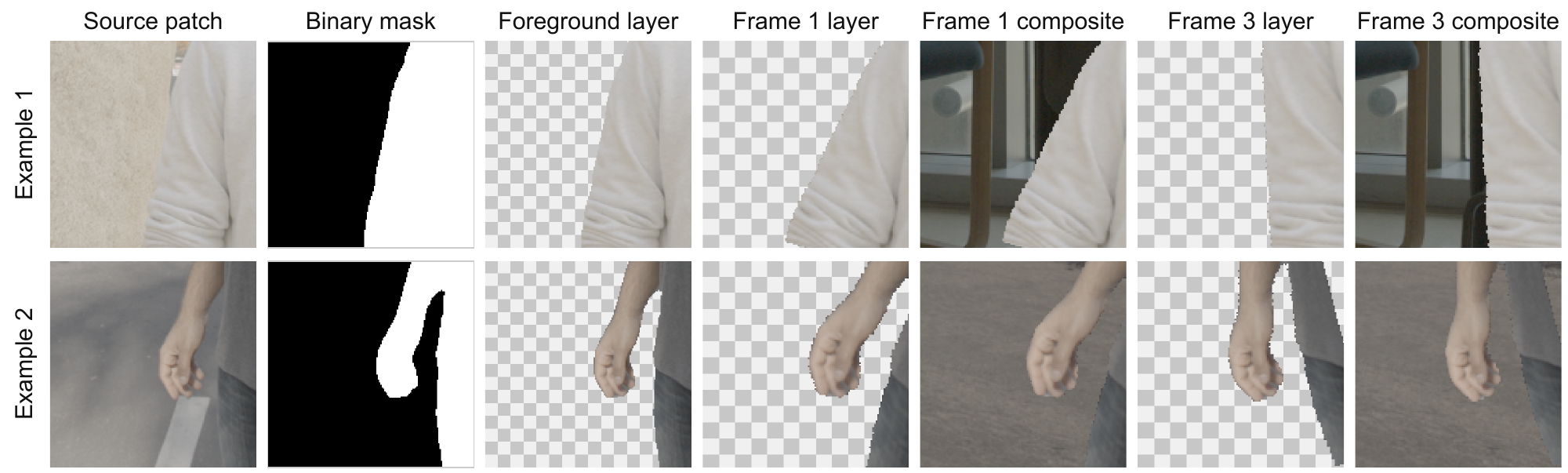}
    \caption{Online foreground-layer motion synthesis: each row traces a stored source crop and binary mask through independently sampled non-reference affine warps ($\mathcal{A}_1, \mathcal{A}_3$) and radiance-domain composites, while the reference frame and HDR target retain the untransformed geometry ($\mathcal{A}_2 = \mathcal{I}$).}
    \label{fig:app_hbs_fg_composition}
  \end{subfigure}
  \caption{Visualization of offline foreground extraction and online foreground-motion composition in HBS.}
  \label{fig:app_hbs_foreground_pipeline}
\end{figure*}

\subsection{Spatial-Level Sampling}
\label{app:hbs_spatial}

\paragraph{Anisotropic local radiance modulation.}
To synthesize smooth spatially varying illumination without sharp boundaries, we sample a center $c=(c_x, c_y)$ uniformly over the $h\times w$ training patch and define rotated coordinates $x' = R(\vartheta)(x-c) = (x_1', x_2')$:
\begin{equation}
\Omega(x) = \exp\!\left[-\frac{1}{2}\!\left(\frac{x_1'^2}{\sigma_{\mathrm{long}}^2} + \frac{x_2'^2}{\sigma_{\mathrm{short}}^2}\right)\right]
\label{eq:app_radiance_field}
\end{equation}
Given a sampled amplitude $a_i$, an LDR-domain gain map is formed and converted into linear-domain radiance modulation $G_i(x)$ used in Eq.~\eqref{eq:hbs_spatial}:
\begin{equation}
G_i^{\mathrm{ldr}}(x) = 1 + (a_i - 1)\Omega(x), \qquad G_i(x) = \bigl[G_i^{\mathrm{ldr}}(x)\bigr]^{\gamma_0}
\label{eq:app_local_radiance}
\end{equation}

\paragraph{Signal-dependent sensor noise.}
Following Poissonian--Gaussian sensor noise models~\cite{foi2008poissonian,hu2020sensorrealistic}, noise is added after exposure integration to the sensor signal $S_i(x)$:
\begin{equation}
n_i(x) = w_i(x)\sqrt{a_n S_i(x) + \sigma_r^2}\,\xi_i(x)
\label{eq:app_noise}
\end{equation}
where $\xi_i(x)\sim\mathcal{N}(0,1)$ is standard Gaussian noise, $a_n$ is the shot-noise variance coefficient, and $\sigma_r$ is the read-noise standard deviation ($b_n=\sigma_r^2$ in Eq.~\eqref{eq:hbs_rendering}). To concentrate corruption realistically in low-SNR shadow regions, the soft mask $w_i(x)$ is computed as the $1.2$-th power of the product of two smoothstep masks derived from Gaussian-smoothed maximum-channel intensity ($\sigma=1$ pixel, decreasing from $1$ to $0$ over $[0.04, 0.14]$) and Gaussian-smoothed luminance ($\sigma=2$ pixels, decreasing over $[0.03, 0.16]$). Parameter supports are listed in Table~\ref{tab:app_spatial_params}.

\begin{table}[!htbp]
\centering
\caption{Spatial-level parameters for local radiance modulation and signal-dependent sensor noise.}
\label{tab:app_spatial_params}
\footnotesize
\setlength{\tabcolsep}{3pt}
\begin{tabular*}{\columnwidth}{@{\extracolsep{\fill}}lp{0.62\columnwidth}@{}}
\toprule
Variable & Discrete realization \\
\midrule
Center $c$ & Uniform over the $h\times w$ training patch. \\
Long axis $\sigma_{\mathrm{long}}$ & $\mathcal{U}\bigl(\max\{12, 0.19w\},\; \max\{20, 0.50w\}\bigr)$. \\
Axis ratio & $\sigma_{\mathrm{short}}/\sigma_{\mathrm{long}} \sim \mathcal{U}(0.5, 1.0)$. \\
Orientation $\vartheta$ & $\mathcal{U}(0, \pi)$. \\
Short-frame gain $a_1$ & $\mathcal{U}(0.7, 0.9)$. \\
Long-frame gain $a_3$ & $\mathcal{U}(1.1, 1.5)$. \\
Shot coeff.\ $a_n$ & $\operatorname{LogUniform}(3\times 10^{-5},\; 2\times 10^{-4})$. \\
Read-noise std.\ $\sigma_r$ & $\operatorname{LogUniform}(2\times 10^{-4},\; 1.2\times 10^{-3})$. \\
\bottomrule
\end{tabular*}
\end{table}

\subsection{Foreground-Bank Construction and Visualization}
\label{app:hbs_foreground_params}

To build the offline foreground-radiance bank from the training split, each training HDR reference $H$ is $\mu$-law tone-mapped ($\mu=5000$), segmented with frozen Grounding DINO~\cite{liu2024grounding} and SAM~2~\cite{ravi2025sam2} (\eg, \textit{person}, \textit{car}, \textit{robot}), and refined via morphological screening. We store up to $2{,}000$ boundary-centered $160\times 160$ radiance--mask crops per dataset with central $128\times 128$ occupancy in $[0.06, 0.55]$. Online, non-reference frames receive independent affine warps (rotation $[-15^\circ, 15^\circ]$, scale $[0.85, 1.15]$, translation $[-14, 14]$~px) while the reference and $H$ remain unwarped (Fig.~\ref{fig:app_hbs_foreground_pipeline}).

\subsection{Discrete Rendering Pipeline and Supervision Rules}
\label{app:hbs_pipeline}

Base linear-domain radiance estimates are initialized as
\begin{equation}
E_i^0 =
\begin{cases}
I_i^{\gamma_0}/t_i, & \text{Route B}, \\
H, & \text{Route C}
\end{cases}
\qquad i\in\{1,2,3\}
\label{eq:app_routes}
\end{equation}
For example, on Kalantari's dataset, Routes~A, B, and~C are sampled with probabilities $0.30$, $0.60$, and $0.10$, respectively.

\begin{figure*}[!t]
  \centering
  \includegraphics[width=0.92\textwidth]{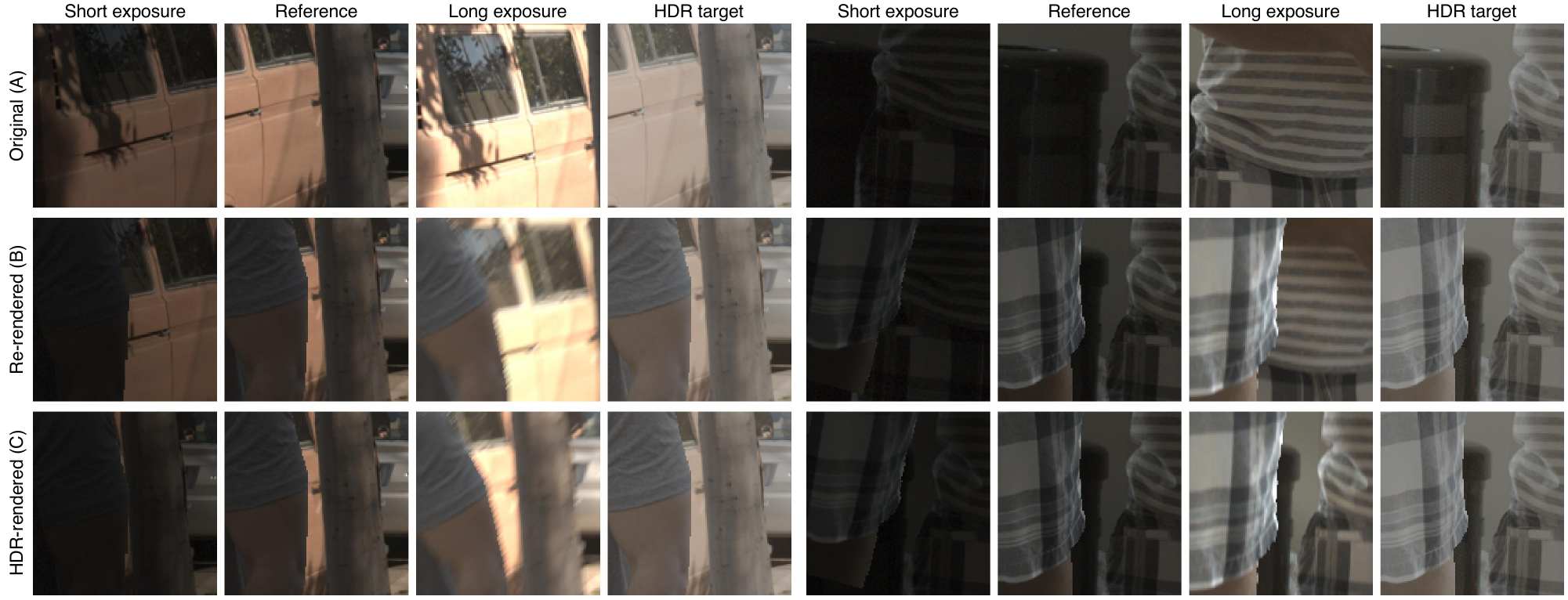}
  \caption{Content-matched examples from the three HBS construction routes on Kalantari's training split. Each example shows the short, reference, and long exposures alongside the HDR target for Route~A (original capture), Route~B (bracket re-rendering), and Route~C (HDR-to-bracket rendering). For visual comparison, Routes~B and~C share identical sampled capture states.}
  \label{fig:app_hbs_route_examples}
\end{figure*}

Once the hierarchical variables are sampled, the discrete pipeline executes in imaging order: foreground compositing and local radiance modulation (Eqs.~\eqref{eq:hbs_spatial} and~\eqref{eq:app_local_radiance}), inter-frame translation and blur convolution (Eqs.~\eqref{eq:app_translation}--\eqref{eq:app_blur}), exposure scaling, signal-dependent noise injection (Eq.~\eqref{eq:app_noise}), clipping, shared ISP mapping (Eq.~\eqref{eq:app_isp}), and 16-bit quantization $\mathcal{Q}_{16}$:
\begin{equation}
\begin{aligned}
S_i &= t_i \rho_i \, \bigl[\kappa_i * \mathcal{W}_{\Delta_i}(E_i)\bigr], \\
\widetilde{I}_i &= \mathcal{Q}_{16}\Bigl(\,\mathcal{P}_{\boldsymbol{\psi}}\bigl([S_i + n_i]_{0}^{1}\bigr)\Bigr)
\end{aligned}
\label{eq:app_discrete_pipeline}
\end{equation}
Supervision consistency is maintained by keeping observation-specific LDR variations (exposure shifts, non-reference displacement and blur, sensor noise, clipping, and quantization) confined to the input frames while propagating scene-level radiance, color, and reference-frame foreground transformations consistently to $H$ (followed by clipping to $[0,1]$). Figure~\ref{fig:app_hbs_route_examples} shows content-matched examples across Routes~A, B, and~C under identical sampled capture states, illustrating how both synthetic routes preserve valid exposure ordering and reference alignment while enriching clipping, low-signal noise, local illumination variation, and foreground motion.

\section{Implementation and Evaluation Details}
\label{app:eval_protocols}

\begin{figure*}[!t]
\renewcommand{\thefigure}{C.1}
\centering
\includegraphics[width=0.94\textwidth]{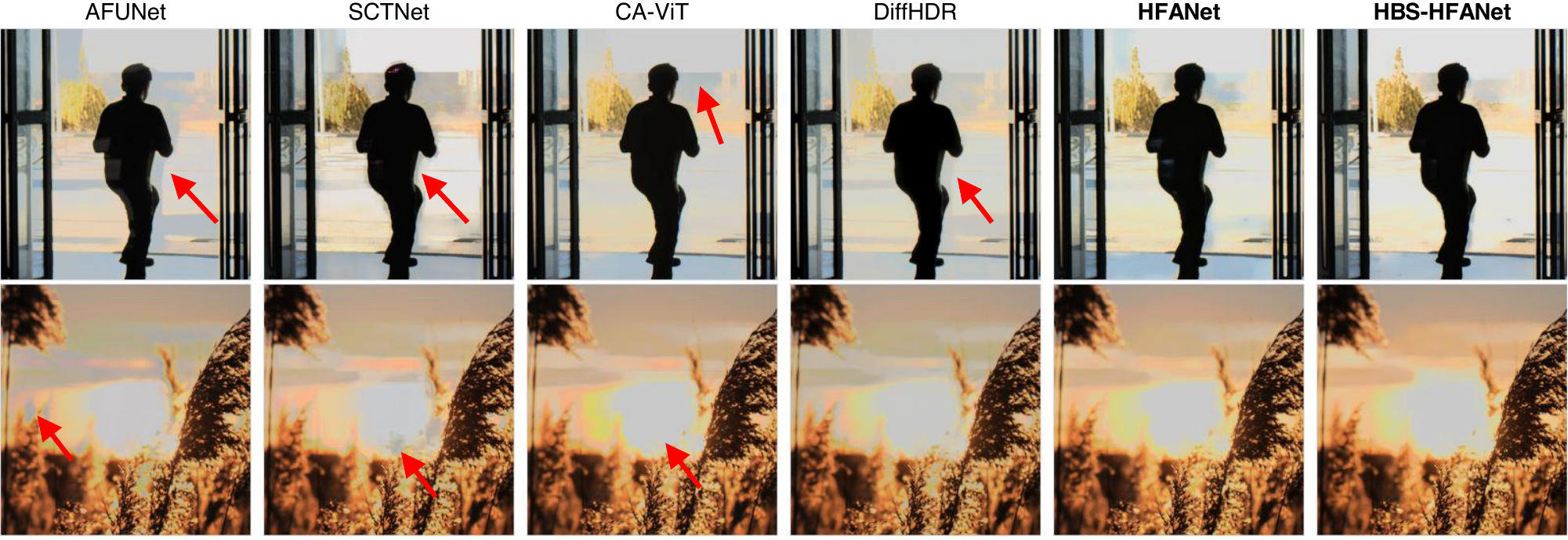}
\caption{Qualitative comparisons on Tursun's dataset~\cite{tursun2016objective} without ground-truth HDR. All models are trained on Kalantari's dataset~\cite{kalantari2017deep} and tone-mapped using the Reinhard operator~\cite{reinhard2002photographic}.}
\label{fig:app_tursun_qualitative}
\end{figure*}

\begin{itemize}[topsep=3pt,itemsep=2pt]
\item \textbf{Key HFANet configuration.} HFANet operates at full input resolution throughout the network with per-exposure shallow feature width $C=20$ and frame-specific adaptive dictionaries of $K=16$ entries in HFAM. The fusion backbone stacks $N_2=4$ RLAGs with $N_1=3$ LGA blocks per group (width $60$, $4$ attention heads, $8\times 8$ shifted local windows, and $3\times 3$ depthwise LePE in Global Linear MHSA), followed by a $3\times 3$ convolutional reconstruction head with $\operatorname{Sigmoid}$ output.
\item \textbf{Training protocol.} All HFANet runs share the unified optimization setup in Sec.~\ref{sec:experimental_setup} across all three benchmarks under Eq.~\eqref{eq:training_objective}, whereas HBS-trained competing baselines (CA-ViT, SCTNet, and AFUNet) retain their respective training configurations with HBS enabled.
\item \textbf{Baseline provenance and benchmarking.} Standard-training scores for competing methods in Tables~\ref{tab:kalantari_quantitative}--\ref{tab:hu_quantitative} are compiled from their original publications and established benchmarks~\cite{tel2023alignment,hu2024generating,li2025afunet,zhou2026sfi}, while HFANet and HBS-trained variants are evaluated in our codebase. Efficiency metrics (Table~\ref{tab:efficiency}) are measured locally on the same RTX~3090 GPU using official inference scripts whenever available.
\end{itemize}

\section{Additional Qualitative Comparisons}
\label{app:qualitative}

Figure~\ref{fig:app_tursun_qualitative} presents additional qualitative comparisons on Tursun's dataset~\cite{tursun2016objective}, a standard dynamic HDR benchmark without ground-truth HDR references. Following common evaluation practice~\cite{yan2019attention,tel2023alignment}, all compared models are trained on Kalantari's dataset~\cite{kalantari2017deep} and visualized with the Reinhard tone-mapping operator~\cite{reinhard2002photographic}. Under challenging moving silhouettes, backlit backgrounds, and high-contrast illumination, HFANet and HBS-HFANet recover sharper boundaries while more effectively suppressing ghosting and color artifacts than competing methods.

\end{document}